\documentclass[12pt,letterpaper]{article}

\usepackage[T1]{fontenc}
\usepackage[utf8]{inputenc}
\usepackage{lmodern}
\usepackage[margin=1in]{geometry}
\usepackage{amsmath,amssymb,amsthm}
\usepackage{microtype}
\usepackage{booktabs,tabularx}
\usepackage{graphicx} 
\usepackage{xcolor}
\usepackage{tikz}
\usetikzlibrary{arrows.meta,decorations.pathreplacing}

\usepackage[
    backend=biber,
    style=numeric-comp,
    sorting=none,
    natbib=true
]{biblatex}
\usepackage[hidelinks]{hyperref}
\usepackage[nameinlink,noabbrev]{cleveref}

\newtheorem{theorem}{Theorem}[section] 
\newtheorem{proposition}[theorem]{Proposition}

\theoremstyle{definition}

\newtheorem{assumption}[theorem]{Assumption}
\theoremstyle{remark}

\crefname{assumption}{Assumption}{Assumptions}
\Crefname{assumption}{Assumption}{Assumptions}

\AddToHook{env/theorem/begin}{\crefalias{section}{theorem}}
\newcommand{\TheoremReferenceType}[1]{%
  \AddToHook{env/#1/begin}{%
    \crefalias{section}{#1}%
    \crefalias{theorem}{#1}%
  }%
}
\TheoremReferenceType{proposition}
\TheoremReferenceType{corollary}
\TheoremReferenceType{lemma}
\TheoremReferenceType{definition}
\TheoremReferenceType{assumption}
\TheoremReferenceType{remark}

\newcommand{\X}{\mathcal X}
\newcommand{\Z}{\mathcal Z}
\newcommand{\R}{\mathbb R}

\definecolor{todocolor}{RGB}{155,35,35}

\title{Latent Twins for Delay Differential Equations}
\author{%
  Matthias Chung\thanks{Corresponding author.
    \href{mailto:matthias.chung@emory.edu}{\texttt{matthias.chung@emory.edu}}.},
  Riley Yizhou Chen, and Yutong Bu\\[0.5em]
  \small Department of Mathematics, Emory University\\
  \small 400 Dowman Drive, Atlanta, GA 30322, USA
}
\date{}

\begin{document}
\maketitle

\begin{abstract}
Delay differential equations (DDEs) evolve on infinite-dimensional history spaces, making history representation central to prediction. We develop DDE Latent Twins, a scientific machine learning approach that learns finite-time solution operators from data. The model encodes a history, evolves its latent representation, and decodes the complete future history at a requested time. Direct evaluation avoids numerical time stepping during inference. We derive an error bound separating discretization, reconstruction, and latent evolution, and construct compatible latent representations that enforce history-dependent conservation laws and energy inequalities in the numerical reconstruction. Six numerical experiments demonstrate accurate history prediction, efficient direct queries, recovery of machining stability boundaries, and compression of large sampled histories in delayed spatial systems. Physics-conforming constructions preserve history-dependent conserved quantities and satisfy prescribed energy inequalities by design. Together, these results establish DDE Latent Twins as a versatile operator-learning approach for delayed dynamics, combining compact learned history representations, direct finite-time prediction, and enforceable physical structure.
\end{abstract}

\section{Introduction}\label{sec:introduction}

Many dynamical systems are governed by delayed feedback, so that their future evolution depends not only on the current state but also on its recent history. For a fixed delay $\tau>0$, consider a delay differential equation (DDE) of the form
\begin{equation}\label{eq:discrete-delay}
    x'(t)=f\bigl(x(t),x(t-\tau)\bigr),
    \qquad x(t)\in\R^n.
\end{equation}
At time $s$, the required initial data are given by the \emph{history segment}
\begin{equation}\label{eq:history-intro}
    X_s(r)=x(s+r),
    \qquad r\in[-\tau,0],
\end{equation}
which represents the trajectory over the preceding interval $[s-\tau,s]$. For scalar and vector DDEs, we consider continuous histories in the Banach space
\[
    \X=C([-\tau,0];\R^n),
\]
equipped with the supremum norm.

If $f$ is locally Lipschitz, each initial history
$X_s\in\X$ prescribed at time $s$ determines a unique
maximal solution $x:[s-\tau,T)\to\R^n$,
with $T\in(s,\infty]$, satisfying
$x(s+r)=X_s(r)$ for $r\in[-\tau,0]$
and \Cref{eq:discrete-delay} for $s<t<T$
\citep{hale1993introduction,bellen2003numerical}.
We denote the corresponding \emph{solution operator} by


We denote the corresponding \emph{solution operator} by
\begin{equation}\label{eq:solution-operator-intro}
    X_t=\Phi(t;s,X_s),
    \qquad s\le t<T,
\end{equation}
where $X_t(r)=x(t+r)$ for $r\in[-\tau,0]$. Hence, the history segment $X_t$ provides a state for which the dynamics are Markovian. Thus, $\Phi(t;s,\cdot)$ maps histories over $[s-\tau,s]$ to histories over $[t-\tau,t]$, acting on the infinite-dimensional space $\X$.

Numerically approximating time delay evolution can become computationally challenging. DDE solvers must provide delayed solution values as integration proceeds and account for the regularity changes that can arise from the initial history \citep{shampine2001solving,bellen2003numerical}. Conventional DDE solvers therefore advance the solution step by step in time, even when only the history at a specified future time is needed. The computational burden is especially pronounced in applications requiring repeated solution queries, including parameter studies, optimization, uncertainty quantification, and inverse problems. These and other challenges have motivated data-driven surrogates for delayed dynamics. Representative approaches include neural DDEs \citep{zhu2021neural,monsel2024time}, physics-informed methods \citep{yao2026physics}, and neural-operator and history-encoding approaches \citep{feng2024modeling,pradeleix2025learning,shikhman2026hs}, as reviewed in \Cref{sec:history}.

To reduce the computational cost of repeated solution queries, we introduce a data-driven \emph{DDE Latent Twin} that directly
approximates the solution operator through a latent
representation of solution histories. Building on the encode--evolve--decode principle of Latent Twins \citep{chung2026latent,chung2026physics,chung2026stochastic,verma2026latent}, the proposed surrogate takes the form
\begin{equation}\label{eq:pipeline}
    \Psi(t;s,\cdot):\qquad
    X_s
    \xrightarrow{\ e\ }
    z_s
    \xrightarrow{\ m_{s\to t}\ }
    \widehat z_t
    \xrightarrow{\ d\ }
    \widehat X_t,
\end{equation}
aiming to approximate the underlying map $\Phi$,
\begin{equation}\label{eq:latent-twin-intro}
    \widehat X_t
    =\Psi(t;s,X_s)
    =\bigl(d\circ m_{s\to t}\circ e\bigr)(X_s)
    \approx
    \Phi(t;s,X_s)
    =X_t.
\end{equation}

\begin{figure}[tb]
\centering
\begingroup
\definecolor{historyBlue}{HTML}{0072B2}
\definecolor{decoderRed}{HTML}{D55E00}
\definecolor{latentPurple}{HTML}{7560A8}
\definecolor{latentPink}{HTML}{A8608A}
\definecolor{predictionPurple}{HTML}{64419A}
\definecolor{solutionGreen}{HTML}{2B7A4B}

\begin{tikzpicture}[
    >=Latex,
    font=\small,
    line cap=round,
    line join=round,
    history/.style={
        draw=black!40, line width=0.5pt,
        rounded corners=3pt,
        minimum width=3.1cm, minimum height=1.7cm
    },
    code/.style={
        draw=latentPurple, fill=latentPurple!7,
        line width=0.6pt, rounded corners=5pt,
        minimum width=2.0cm, minimum height=0.65cm
    },
    inference/.style={->, line width=1.1pt},
    auxiliary/.style={
        ->, line width=1.0pt, dash pattern=on 4pt off 4pt
    },
    pics/historyAxes/.style args={#1}{code={
        \draw[->,black!45,line width=0.45pt]
            (-1.2,-0.50) -- (1.25,-0.50)
            node[above left,font=\scriptsize] {time};
        \draw[black!45,line width=0.45pt]
            (-1.2,-0.50) -- (-1.2,0.60);
        \node[below,font=\scriptsize] at (-1.15,-0.50) {$#1-\tau$};
        \node[below,font=\scriptsize] at (1.10,-0.50) {$#1$};
    }}
]

\node[history,fill=historyBlue!3,
    label=above:{source history $X_s$}]
    (source) at (0,1.3) {};
\node[history,fill=decoderRed!2,
    label={[align=center,font=\footnotesize]above:{%
        \textcolor{solutionGreen}{target history $X_t$}\\[1pt]
        \textcolor{predictionPurple}{predicted target history $\widehat X_t$}%
    }}]
    (prediction) at (7.8,1.3) {};
\node[code] (zs) at (0,-1.1) {$\mathcal Z$};
\node[code] (latentTarget) at (7.8,-1.1) {$\mathcal Z$};
\node[history,fill=historyBlue!3,
    label=below:{source reconstruction $\widehat X_s$}]
    (reconstruction) at (0,-3.6) {};
\node[history,fill=black!1,
    label=below:{target history $X_t$}]
    (target) at (7.8,-3.6) {};

\begin{scope}[shift={(source.center)}]
    \pic {historyAxes=s};
    \draw[historyBlue,line width=1.2pt]
        (-1.15,0.16)
        .. controls (-0.75,0.66) and (-0.40,-0.43) .. (0.05,0.02)
        .. controls (0.50,0.48) and (0.85,0.24) .. (1.15,0.38);
\end{scope}

\begin{scope}[shift={(prediction.center)}]
    \pic {historyAxes=t};
    \draw[solutionGreen!90,line width=1.0pt]
        (-1.15,0.32)
        .. controls (-0.72,0.59) and (-0.40,-0.40) .. (0.05,-0.12)
        .. controls (0.57,0.22) and (0.82,0.68) .. (1.15,0.29);
    \draw[predictionPurple,line width=1.45pt,
        dash pattern=on 4.3pt off 3.1pt]
        (-1.15,0.33)
        .. controls (-0.72,0.56) and (-0.40,-0.34) .. (0.05,-0.07)
        .. controls (0.57,0.27) and (0.82,0.72) .. (1.15,0.33);
\end{scope}

\begin{scope}[shift={(reconstruction.center)}]
    \pic {historyAxes=s};
    \draw[historyBlue,line width=1.2pt,
        dash pattern=on 3.5pt off 2.4pt]
        (-1.15,0.14)
        .. controls (-0.75,0.62) and (-0.40,-0.40) .. (0.05,0.04)
        .. controls (0.50,0.44) and (0.85,0.28) .. (1.15,0.36);
\end{scope}

\begin{scope}[shift={(target.center)}]
    \pic {historyAxes=t};
    \draw[solutionGreen,line width=1.15pt]
        (-1.15,0.32)
        .. controls (-0.72,0.59) and (-0.40,-0.40) .. (0.05,-0.12)
        .. controls (0.57,0.22) and (0.82,0.68) .. (1.15,0.29);
\end{scope}

\draw[auxiliary,solutionGreen]
    (source.east) -- (prediction.west);
\node[anchor=south,align=center,text=solutionGreen]
    at (3.9,1.47)
    {solution operator\\[1pt]$X_t=\Phi(t;s,X_s)$};

\shade[left color=historyBlue,right color=decoderRed,
    middle color=latentPurple,shading angle=90]
    (1.55,0.475)
    .. controls (2.90,-0.475) and (4.90,-0.475) .. (6.069,0.363)
    -- (6.028,0.421) -- (6.25,0.45) -- (6.140,0.255)
    -- (6.101,0.313)
    .. controls (4.90,-0.525) and (2.90,-0.525) .. (1.55,0.425)
    -- cycle;
\node[anchor=south,align=center,text=latentPurple]
    at (3.9,0.06)
    {Latent Twin\\[1pt]$\widehat X_t=\Psi(t;s,X_s)$};

\draw[inference,historyBlue]
    (source.south) -- node[left] {$e$} (zs.north);
\draw[inference,latentPink]
    (zs.east) -- node[above,text=black] {$m_{s\to t}$}
    (latentTarget.west);
\draw[inference,decoderRed]
    (latentTarget.north) -- node[left] {$d$} (prediction.south);

\draw[auxiliary,decoderRed]
    (zs.south) -- node[left] {$d$} (reconstruction.north);
\draw[auxiliary,historyBlue]
    (target.north) -- node[left] {$e$} (latentTarget.south);

\end{tikzpicture}

\endgroup

\caption{DDE Latent Twin in history and latent spaces. The source history is encoded, evolved in latent space, and decoded into a predicted target history. Green denotes the exact solution operator and target history; purple denotes the surrogate prediction. The dashed auxiliary branches show source reconstruction and encoding of the reference target during training. Both latent boxes denote the space $\Z$. History curves are schematic, and $P_N$ and $R_N$
are suppressed for clarity.} \label{fig:architecture}
\end{figure}
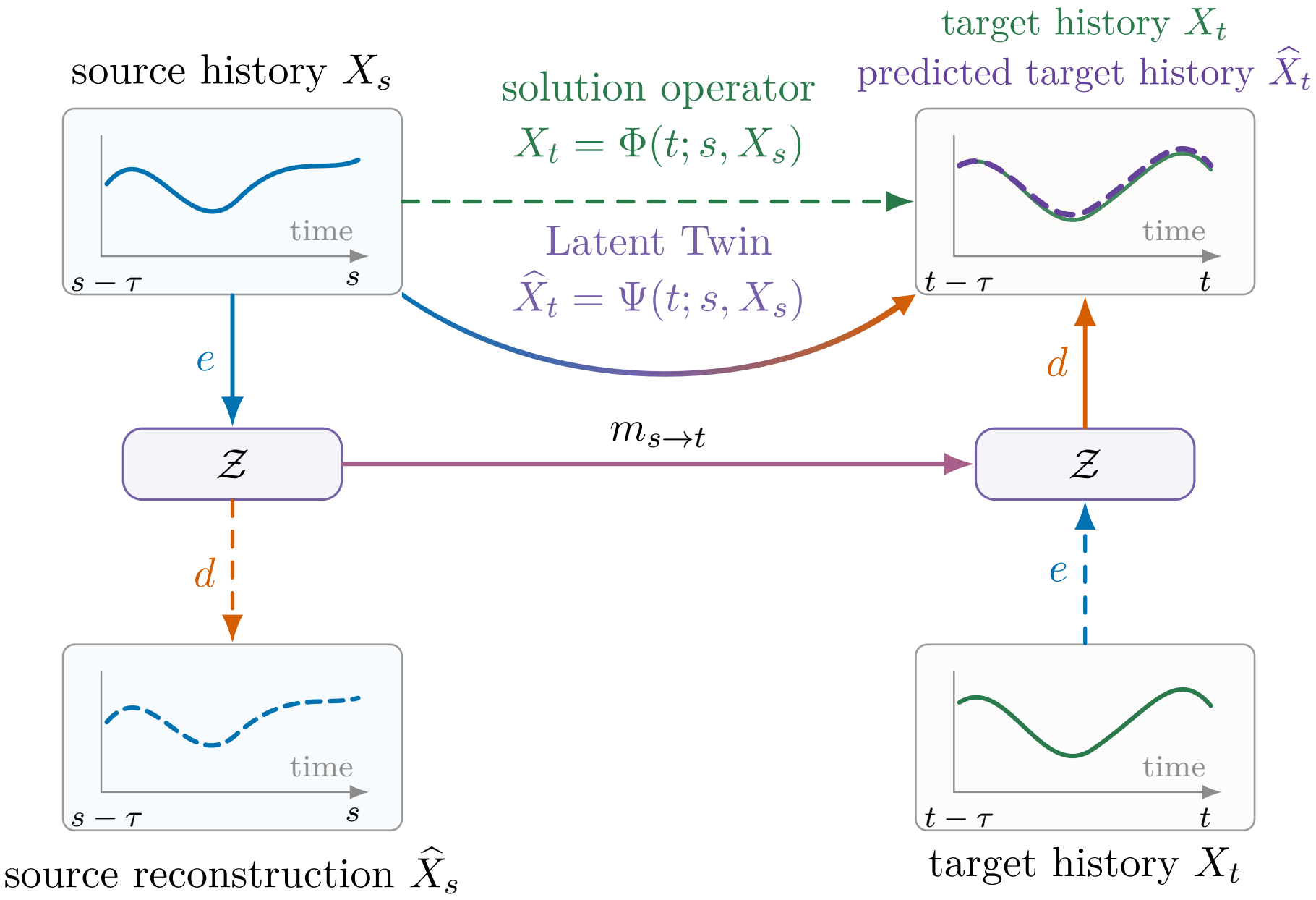

We refer to $\Psi$ as the \emph{DDE Latent Twin}. \Cref{fig:architecture} illustrates its encode--evolve--decode construction on history states. The encoder and decoder act on numerical representations of solution histories, with $d\circ e\approx \mathrm{id}$ on the family of represented histories. Here and below, our notation suppresses trainable parameter $\theta$ dependence for readability.

Our formulation offers two principal advantages. First, a learned latent representation can provide a compact approximation of solution histories without restricting them to a prescribed approximation space. Second, the map $m_{s\to t}$ directly predicts the history at an arbitrary future time $t\leq t_{\max}$ from the history at $s$, without numerically integrating the original DDE or a reduced latent differential equation during inference.

The main contributions of this work are threefold. First, we formulate a history-space Latent Twin approximation of the DDE solution operator that accommodates both prescribed and learned history representations. Second, under explicit approximation and compatibility assumptions, we derive an error bound separating history discretization, reconstruction, and latent evolution errors, together with conditions controlling conservation errors after reconstruction (\Cref{thm:lt-error,prop:conformity}). Third, we develop concrete constructions that enforce history-dependent conservation laws and numerical energy inequalities, and investigate the accuracy, computational cost, and stability predictions of DDE Latent Twins in six numerical experiments (\Cref{sec:experiments}).

The six experiments in \Cref{sec:experiments} examine learned and prescribed history representations, history-dependent conservation, nonlinear prediction and computational cost, machining stability boundaries, and compression and energy conformity in delayed spatial systems. \Cref{sec:discussion} concludes with limitations and future directions.

\section{Background on numerical methods and surrogate models for delay differential equations}
\label{sec:history}

\subsection{Classical numerical methods}

Classical numerical methods for DDEs extend numerical integration techniques for ordinary differential equations to account for delayed solution values. A fundamental approach is the method of steps: for the DDE in \Cref{eq:discrete-delay}, the delayed values $x(t-\tau)$ on the first integration interval $[s,s+\tau]$ are supplied by the prescribed history on $[s-\tau,s]$. On subsequent intervals, they are obtained from the previously computed solution.

The DDE can therefore be solved through a succession of ordinary differential equation initial-value problems \citep{hale1993introduction,bellen2003numerical}. Practical DDE solvers, including widely used Runge--Kutta methods such as MATLAB's \texttt{dde23}, combine numerical time integration with interpolation of stored solution values to evaluate delayed arguments \citep{shampine2001solving,bellen2003numerical}.  These methods provide accurate reference trajectories but require time integration to reach each prescribed future time, which can become computationally expensive in particular in applications involving repeated solution queries.

\subsection{Finite-dimensional approximation of solution histories}

A different classical approach approximates the evolution of solution histories $X_t$ in a finite dimensional function space. In particular, \citet{ito1986legendre} developed a Legendre--tau approximation for delay differential equations. The history segment is approximated by a truncated expansion
\begin{equation}\label{eq:legendre-history}
    X_t(r)\approx \sum_{j=0}^{\ell} a_j(t)P_j(r),
    \qquad r\in[-\tau,0].
\end{equation}
Here $P_j$ denotes the shifted Legendre polynomial of degree $j$ on $[-\tau,0]$, $a_j(t)\in\R^n$ is a time-dependent coefficient, and $\ell$ is the polynomial degree. The resulting coefficient vector has dimension $m=n(\ell+1)$. The approximation yields a finite-dimensional differential system for the coefficients, whose numerical integration describes the evolution of the approximate history. Convergence of this construction is established for the class of equations considered in \citet{ito1986legendre}.

The Legendre--tau method can be interpreted as a classical
encode--evolve--decode construction, where the representation is determined by a prescribed polynomial basis and the coefficient evolution follows a finite-dimensional predetermined dynamical system. In contrast, the DDE Latent Twin allows for learned history representations and a learned evolution operator. We examine this connection more closely in \Cref{sub:lineardde}, where both approaches are formulated within the same operator factorization.

\subsection{Learning-based surrogate models}

Learning-based approaches to DDEs differ in their approximation target: the delayed vector field $f$, a solution trajectory for a prescribed initial history, or the solution operator acting on a family of histories. Neural DDEs parameterize the delayed dynamics using neural networks and subsequently integrate the learned differential equation \citep{zhu2021neural,ji2022learning,monsel2024time}. Similarly, \citet{luo2026smoonet} introduced a smooth operator neural network to approximate the history-dependent dynamics of functional differential equations, with prediction obtained by solving the learned equation. Physics-informed neural networks (PINNs) instead approximate a solution by minimizing the DDE residual while enforcing a prescribed initial history \citep{yao2026physics}. Standard PINNs therefore learn the solution associated with a particular initial history, rather than a map that predicts future histories from arbitrary initial histories.

Other approaches learn mappings that explicitly incorporate historical information. \citet{feng2024modeling} employed Fourier neural operators to model high-dimensional time-delay chaotic dynamics. More recently, \citet{shikhman2026hs} introduced a history-space Fourier neural operator for memory-dependent partial differential equations. Its shift-and-append formulation transports the known portion of the history exactly while learning the newly generated solution values; longer predictions can be obtained through recursive application of the learned update. A complementary direction concerns the representation of historical information. For example, \citet{pradeleix2025learning} used truncated path signatures to encode past trajectories within learned dynamical models. A related operator-theoretic approach was developed by \citet{rajkumar2026on}, who constructed Koopman-based predictors for nonlinear DDEs using history discretization and reconstruction, together with error bounds separating discretization, kernel interpolation, and learning errors.

More generally, neural-operator architectures such as DeepONet \citep{lu2021learning} provide a framework for learning mappings between functions. Autoencoder-based Koopman models also combine nonlinear representations with linear latent evolution \citep{lusch2018deep}. Here, we focus on finite-time solution operators that map complete DDE histories to future histories. The Latent Twin factorization accommodates prescribed or learned representations and supports separate analysis of history representation, latent evolution, and physical conformity.

\section{Latent Twin formulation and analysis}
\label{sec:method}

The evolution of a DDE can equivalently be formulated through a first-order transport partial differential equation (PDE) on its history interval. For sufficiently regular solutions, the history $X(t,r)=x(t+r)$ satisfies $\partial_t X(t,r)=\partial_r X(t,r)$ for $r\in(-\tau,0)$, together with the dynamic boundary condition $\partial_t X(t,0)=f(X(t,0),X(t,-\tau))$ \citep{hale1993introduction,batkai2005semigroups}. This connection provides a direct link to the function-space solution-operator approximation framework of \citet{chung2026latent}.

\subsection{Latent Twin approximation}
\label{subsec:approximation}

Fix a finite prediction horizon $0<t_{\max}<T$. Let $\mathcal K\subset\X$ be a compact set of admissible histories for which the DDE solution operator $\Phi(t;s,X_s)$ is well-defined for $0\le s\le t\le t_{\max}$. The corresponding set of reachable histories is
\[
    \mathcal K_{t_{\max}} := \left\{ \Phi(t;s,X_s): X_s\in\mathcal K,\quad 0\le s\le t\le t_{\max} \right\}.
\]

We now make explicit the numerical representation and
reconstruction operators, which were suppressed in
\Cref{eq:pipeline,eq:latent-twin-intro} for clarity
\[
    P_N:\X\to\R^N, \qquad \text{and} \qquad R_N:\R^N\to\X,
\]
where $N$ denotes the number of degrees of freedom in the numerical representation, equipped with a norm $\|\cdot\|_{M_N}$. For instance, $P_N$ may represent sampling of solution histories, while $R_N$ denotes a corresponding interpolation operator.

The encoder and decoder are given by
\[
    e:\R^N\to\Z, \qquad\text{and}\qquad d:\Z\to\R^N,
\]
where $\Z\subseteq\R^q$ is the latent space. The latent evolution is described by a family of trainable maps
\[
    m_{s\to t}:\Z\to\Z,
    \qquad s\le t.
\]
For a source history $X_s$, we write
\[
    z_s=e(P_N(X_s)),
    \qquad
    \widehat z_t=m_{s\to t}(z_s).
\]
The resulting DDE Latent Twin directly predicts the future history without recursive evaluation at intermediate times:
\begin{equation}\label{eq:lt-operator}
    \Psi(t;s,X_s)
    =
    (R_N\circ d\circ m_{s\to t}\circ e\circ P_N)(X_s).
\end{equation}
\begin{assumption}[Approximation properties] \label{ass:lt-approximation}
The following approximation and stability properties are assumed to hold.

\begin{enumerate}
    \item \emph{History discretization.} The numerical representation is consistent, \begin{equation}\label{eq:discretization-consistency}
        \lim_{N\to\infty} \|R_N(P_N(X))-X\|_{\X}=0, \qquad X\in\X,
    \end{equation}
    and uniformly stable,
    \begin{equation}\label{eq:discretization-stability}
    \begin{aligned}
        \|P_N(X)-P_N(Y)\|_{M_N} &\le L_P\|X-Y\|_{\X}, && X,Y\in\X,\\
        \|R_N(u)-R_N(v)\|_{\X} &\le L_R\|u-v\|_{M_N}, && u,v\in\R^N,
\end{aligned}
\end{equation}
    with constants $L_P,L_R$ independent of $N$. The discretization error over the reachable histories is
    \begin{equation}\label{eq:disc-error}
        \varepsilon_{\mathrm{disc}} := \sup_{X_s\in\mathcal K_{t_{\max}}} \|R_N(P_N(X_s))-X_s\|_{\X}.
    \end{equation}

    \item \emph{Autoencoder reconstruction.} The decoder $d$ is Lipschitz continuous with constant $L_d$, and the reconstruction error satisfies
    \begin{equation}\label{eq:rep-error}
        \sup_{X_s\in\mathcal K_{t_{\max}}} \|d(e(P_N(X_s)))-  P_N(X_s)\|_{M_N} \le \varepsilon_{\mathrm{auto}}.
    \end{equation}

    \item \emph{Latent evolution.} The latent evolution satisfies
    \begin{equation}\label{eq:evo-error}
        \sup_{\substack{ X_s\in\mathcal K\\ 0\le s\le t\le t_{\max} }} \left\| m_{s\to t}(e(P_N(X_s))) - e(P_N(\Phi(t;s,X_s))) \right\|_{\Z} \le \varepsilon_{\mathrm{latent}}.
    \end{equation}
\end{enumerate}
\end{assumption}

\begin{theorem}[Latent Twin approximation error]
\label{thm:lt-error}
Under \Cref{ass:lt-approximation}, the DDE Latent Twin $\Psi$ defined in \Cref{eq:lt-operator} satisfies
\begin{equation}\label{eq:lt-error-bound}
    \sup_{\substack{ X_s\in\mathcal K\\ 0\le s\le t\le t_{\max} }} \|\Psi(t;s,X_s)-\Phi(t;s,X_s)\|_{\X}
    \le
    \varepsilon_{\mathrm{disc}}
    +L_R\varepsilon_{\mathrm{auto}}
    +L_RL_d\varepsilon_{\mathrm{latent}}.
\end{equation}
\end{theorem}

\begin{proof}
Fix $X_s\in\mathcal K$ and $0\le s\le t\le t_{\max}$ and let
\[
    X_t=\Phi(t;s,X_s),
    \qquad
    z_t=e(P_N(X_t)).
\]
By the definition of the DDE Latent Twin, $\Psi(t;s,X_s)=R_N(d(\widehat z_t))$, where $\widehat z_t=m_{s\to t}(z_s)$. Using the triangle inequality, we obtain
\begin{align*}
    \|\Psi(t;s,X_s)&-X_t\|_{\X}\\
    &\hspace*{-8ex}\le 
    \underbrace{ \|R_N(d(\widehat z_t)) -R_N(d(z_t))\|_{\X} }_{\text{latent evolution}}
    +
    \underbrace{ \|R_N(d(z_t)) -R_N(P_N(X_t))\|_{\X} }_{\text{autoencoder reconstruction}}
    +
    \underbrace{ \|R_N(P_N(X_t))-X_t\|_{\X} }_{\text{history discretization}}.
\end{align*}

For the latent evolution term, Lipschitz continuity of $R_N$ and $d$ yields
\begin{align*}
    \|R_N(d(\widehat z_t)) -R_N(d(z_t))\|_{\X} &\le  L_R L_d \|\widehat z_t-z_t\|_{\Z}\\
    &\qquad = L_RL_d \left\| m_{s\to t}(e(P_N(X_s))) - e(P_N(\Phi(t;s,X_s))) \right\|_{\Z}\\
    &\hspace*{10ex}\le
    L_RL_d\varepsilon_{\mathrm{latent}},
\end{align*}
where the last inequality follows from the latent evolution approximation bound \Cref{eq:evo-error}. For the autoencoder reconstruction term, Lipschitz continuity of $R_N$ implies
\begin{align*}
    \|R_N(d(z_t)) -R_N(P_N(X_t))\|_{\X}
    &\le L_R\|d(z_t)-P_N(X_t)\|_{M_N} = L_R \|d(e(P_N(X_t)))-P_N(X_t)\|_{M_N}\\
    &\le L_R\varepsilon_{\mathrm{auto}},
\end{align*}
since $X_t\in\mathcal K_{t_{\max}}$. Finally, the history discretization term is bounded by
\[
    \|R_N(P_N(X_t))-X_t\|_{\X}  = \|R_N(P_N(X_t))-X_t\|_{\X} \le \varepsilon_{\mathrm{disc}},
\]
again using $X_t\in\mathcal K_{t_{\max}}$. Combining these estimates gives
\[
    \|\Psi(t;s,X_s)-\Phi(t;s,X_s)\|_{\X}
    \le
    \varepsilon_{\mathrm{disc}}
    +
    L_R\varepsilon_{\mathrm{auto}}
    +
    L_RL_d\varepsilon_{\mathrm{latent}}.
\]
Since this estimate holds uniformly over all admissible initial histories and time pairs, taking the supremum yields \Cref{eq:lt-error-bound}, completing the proof.
\end{proof}

The bound separates history discretization, autoencoder reconstruction, and latent evolution errors. If $\mathcal K_{t_{\max}}$ is compact, consistency and
uniform stability imply $\varepsilon_{\mathrm{disc}}\to0$ as $N\to\infty$, and convergence follows if the remaining weighted errors also vanish. Direct prediction avoids error accumulation through intermediate surrogate evaluations.

\subsection{Physics conformity}
\label{sec:structure}

Beyond approximation accuracy, a desirable property of DDE Latent Twins is the preservation of conservation laws satisfied by the underlying dynamics. Following the physics-conforming Latent Twin framework \citep{chung2026physics}, we examine how conservation can be inherited from approximation accuracy or enforced directly in latent space.

Let $C:\X\to\R^p$ be an $L_C$-Lipschitz continuous physical quantity conserved by the underlying DDE, i.e.,
\[
    C(\Phi(t;s,X_s))=C(X_s),
    \qquad X_s\in\mathcal K,\quad
    0\le s\le t\le t_{\max}.
\]
By \Cref{thm:lt-error}, the corresponding conformity error of the DDE Latent Twin satisfies what we call the \emph{a posteriori} bound
\begin{equation}\label{eq:conformity-posteriori}
\begin{aligned}
    \|C(\Psi(t;s,X_s))-C(X_s)\|
    \le L_C\bigl(
        \varepsilon_{\mathrm{disc}}
        +L_R\varepsilon_{\mathrm{auto}}
        +L_RL_d\varepsilon_{\mathrm{latent}}
    \bigr).
\end{aligned}
\end{equation}
Here, \emph{a posteriori} means that conformity follows from prediction accuracy rather than an imposed constraint. Thus, conformity is inherited from the accuracy of the learned solution operator without explicitly enforcing conservation.

Rather than relying on approximation accuracy, we enforce conservation directly in latent space. To this end, we introduce a latent conserved quantity $C_{\Z}:\Z\to\R^p$ and require the latent evolution to preserve it,
\begin{equation}\label{eq:latent-conformity}
    C_{\Z}(\widehat z_t)=C_{\Z}(z_s).
\end{equation}
To ensure that this latent constraint corresponds to the physical conservation law, we impose the compatibility condition
\begin{equation}\label{eq:pullback}
    \|C(R_N(d(z)))-C_{\Z}(z)\|
    \le\varepsilon_{\mathrm{pull}},
    \qquad z\in\{z_s,\widehat z_t\}.
\end{equation}

\begin{proposition}[Physics-conformity transfer]
\label{prop:conformity}
Under \Cref{ass:lt-approximation}, suppose that $C$ is $L_C$-Lipschitz continuous and that \Cref{eq:latent-conformity,eq:pullback} hold.
Then
\begin{equation}\label{eq:conformity-bound}
\begin{aligned}
    \|C(\Psi(t;s,X_s))-C(X_s)\|
    \le
    2\varepsilon_{\mathrm{pull}}
    +L_C\bigl(
        \varepsilon_{\mathrm{disc}}
        +L_R\varepsilon_{\mathrm{auto}}
    \bigr).
\end{aligned}
\end{equation}
\end{proposition}

\begin{proof}
We decompose the conformity error into latent conservation, latent-to-physical compatibility, and reconstruction errors
\begin{align*}
    \|C(\Psi(t;s,X_s))&-C(X_s)\|\\
    &\le
    \underbrace{ \|C(R_N(d(\widehat z_t)))-C_{\Z}(\widehat z_t)\| }_{\text{target compatibility}}
    + \underbrace{ \|C_{\Z}(\widehat z_t)-C_{\Z}(z_s)\| }_{\text{latent conservation}}\\
    &\qquad\qquad+
    \underbrace{ \|C_{\Z}(z_s)-C(R_N(d(z_s)))\| }_{\text{source compatibility}}
    + \underbrace{ \|C(R_N(d(z_s)))-C(X_s)\| }_{\text{source reconstruction}}.
\end{align*}

The target and source compatibility terms are bounded by $\varepsilon_{\mathrm{pull}}$ through \Cref{eq:pullback}, while the latent conservation term vanishes by \Cref{eq:latent-conformity}. By Lipschitz continuity of $C$, the remaining term satisfies
\[
    \|C(R_N(d(z_s)))-C(X_s)\|
    \le L_C\|R_N(d(z_s))-X_s\|_{\X}.
\]
Inserting $R_N(P_N(X_s))$ and using Lipschitz continuity of $R_N$ gives
\begin{align*}
    \|R_N(d(z_s))-X_s\|_{\X}
    &\le
    L_R\|d(e(P_N(X_s)))-P_N(X_s)\|_{M_N}+
    \|R_N(P_N(X_s))-X_s\|_{\X}\\
    &\le
    L_R\varepsilon_{\mathrm{auto}}
    +\varepsilon_{\mathrm{disc}},
\end{align*}
where the last inequality follows from \Cref{eq:rep-error,eq:disc-error}. Combining these estimates proves \Cref{eq:conformity-bound}.
\end{proof}

Proposition~\ref{prop:conformity} provides a structural \emph{a priori} estimate: enforcing latent conservation controls physical conformity through compatibility and reconstruction errors, independently of the latent evolution approximation error. Unlike the a posteriori estimate \Cref{eq:conformity-posteriori}, this guarantee follows from the imposed latent structure rather than from accurate data-driven prediction of the future history.

Note that exact latent conservation in \Cref{eq:latent-conformity} can be relaxed to $\|C_{\Z}(\widehat z_t)-C_{\Z}(z_s)\| \le\varepsilon_{\mathrm{conf}}$ for all admissible source histories and time pairs. The bound in \Cref{eq:conformity-bound} then acquires an additional term $\varepsilon_{\mathrm{conf}}$. A regularization penalty on this defect therefore provides a soft alternative to exact latent conformity.

\paragraph{Dissipation.} The same principle extends to dissipative physical quantities. Let $D:\X\to\R$ be an $L_D$-Lipschitz continuous quantity that is nonincreasing under the DDE evolution. If its latent counterpart $D_{\Z}:\Z\to\R$ satisfies $D_{\Z}(\widehat z_t)\le D_{\Z}(z_s)$ and the corresponding compatibility condition \Cref{eq:pullback} holds with $C$ replaced by $D$, then
\begin{equation}\label{eq:dissipation-bound}
    \bigl[D(\Psi(t;s,X_s))-D(X_s)\bigr]_+
    \le
    2\varepsilon_{\mathrm{pull}}
    +L_D\bigl(
        \varepsilon_{\mathrm{disc}}
        +L_R\varepsilon_{\mathrm{auto}}
    \bigr),
\end{equation} 
where $[a]_+=\max\{a,0\}$ measures violations of the dissipation inequality. Thus, enforcing dissipation in latent space controls physical dissipation independently of the latent evolution approximation error, see \citep{chung2026physics}.

For the delayed wave experiment, energy conformity is established directly in the numerical representation using energy-compatible coordinates; see \Cref{app:wave2d}. This construction treats the derivative-dependent energy separately from the Lipschitz observables considered above.

\section{Numerical experiments} \label{sec:experiments}

Six experiments examine complementary aspects of history-space solution-operator learning. The linear DDE compares learned and prescribed representations, delayed recycling tests exact conservation, and Mackey--Glass examines nonlinear prediction and computational cost. Machining chatter tests stability prediction at new operating conditions, while the spatial recycling and delayed wave equations examine history compression and physical conformity for field-valued states. We first describe the common training objectives, implementation, and evaluation protocol; experiment-specific details are given in the appendix.

\subsection{Training objectives} \label{sec:training}

Reference trajectories are generated from sampled initial histories, and source--target pairs $(X_s,X_t)$ are formed with $X_t=\Phi(t;s,X_s)$. Training uses their numerical representations $P_N(X_s)$ and $P_N(X_t)$. For each pair, we write $z_s=e(P_N(X_s))$, $z_t=e(P_N(X_t))$, and $\widehat z_t=m_{s\to t}(z_s)$. Expectations below are approximated by empirical averages over the sampled pairs.

The autoencoder reconstruction loss is
\begin{equation}\label{eq:loss-rep}
    \mathcal L_{\mathrm{auto}} =\tfrac12\mathbb E\left( \|d(z_s)-P_N(X_s)\|_{M_N}^2 +\|d(z_t)-P_N(X_t)\|_{M_N}^2 \right),
\end{equation}
and the prediction loss is
\begin{equation}\label{eq:loss-pred}
    \mathcal L_{\mathrm{pred}} =\mathbb E\left( \|d(\widehat z_t)-P_N(X_t)\|_{M_N}^2 \right).
\end{equation}
The reported comparisons minimize
\begin{equation}\label{eq:loss-total}
    \mathcal L =\lambda_{\mathrm{auto}}\mathcal L_{\mathrm{auto}} +\lambda_{\mathrm{pred}}\mathcal L_{\mathrm{pred}}.
\end{equation}
The reconstruction term targets history representation, while prediction jointly trains the encoder, latent evolution, and decoder. Loss weights, normalization, and numerical norms are specified for each experiment. The physics-conforming constructions impose the selected conservation or energy constraints through their architecture.

Overlapping history windows provide an additional consistency condition. For $0<t-s<\tau$, the exact histories satisfy $X_t(r)=X_s(r+t-s)$ for $r\in[-\tau,-(t-s)]$.
This motivates the optional loss
\begin{equation}\label{eq:loss-overlap}
    \mathcal L_{\mathrm{over}} =\mathbb E\left( \tfrac{1}{\tau-(t-s)} \int_{-\tau}^{-(t-s)} \left\| \Psi(t;s,X_s)(r) -R_N(P_N(X_s))(r+t-s) \right\|^2\,\mathrm dr \right),
\end{equation}
where the expectation is over pairs with overlapping history windows. The prediction loss already promotes this agreement; the overlap loss emphasizes it explicitly. It is not used in the reported comparisons. Alternatively, an architecture can retain the known portion and predict only the newly generated history.

\begin{figure}[tb]
    \centering
    \includegraphics[width=0.85\linewidth]{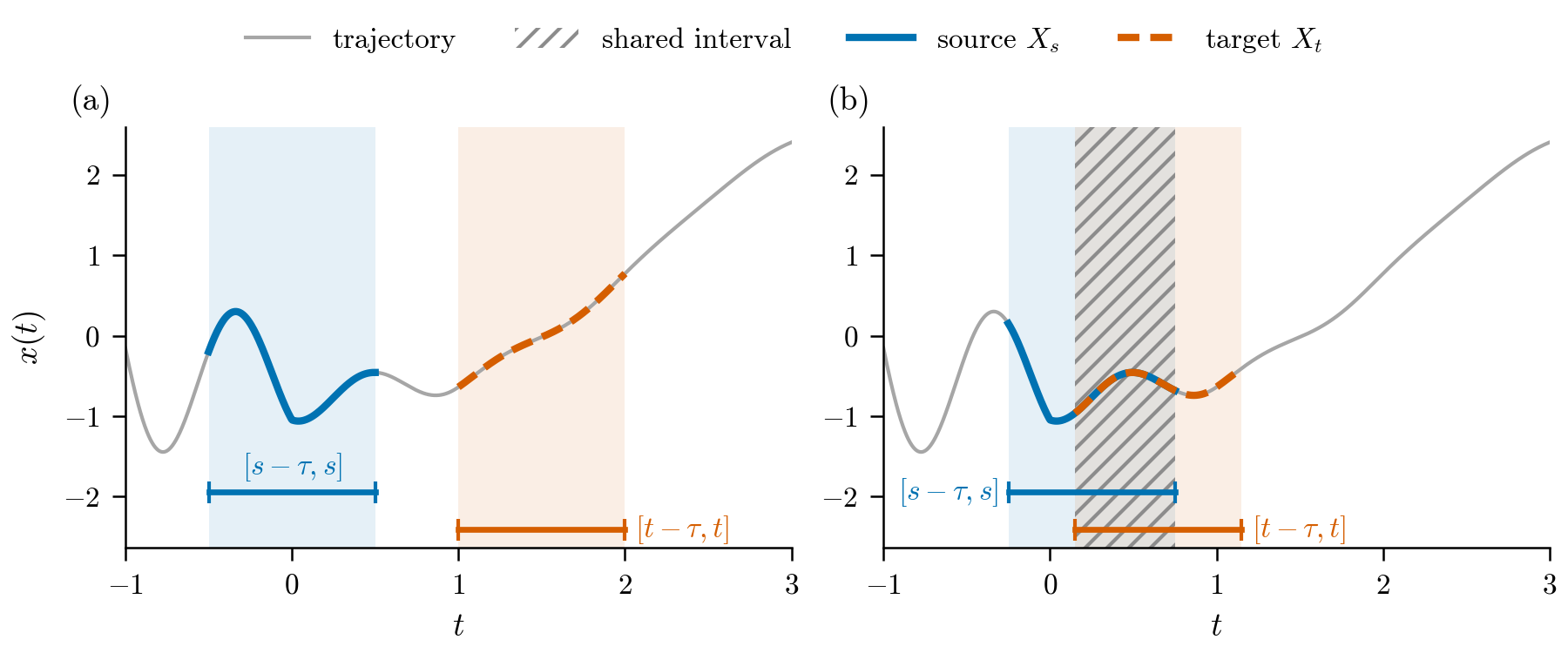}
    \caption{Source and target histories $X_s$ (blue solid) and $X_t$ (orange dashed) along a reference trajectory of \Cref{eq:canonical-dde}. Shading marks $[s-\tau,s]$ and $[t-\tau,t]$. Left: disjoint history intervals. Right: overlapping intervals, sharing the trajectory on $[t-\tau,s]$. In relative history coordinates, $X_t(r)=X_s(r+t-s)$ for $r\in[-\tau,-(t-s)]$.} \label{fig:stSampling}
\end{figure}

The general formulation accommodates different trainable finite-time latent maps, including nonlinear neural-network parameterizations. For simplicity and explicit control of latent structure, all six experiments use matrix-exponential evolution,
\begin{equation}\label{eq:latent-parameterization}
    \widehat z_t=m_{s\to t}(z_s)
    =\mathrm e^{(t-s)A}z_s,
\end{equation}
where the generator $A$ is learned jointly with the encoder and decoder. This parameterization satisfies $m_{s\to s}(z)=z$ by construction and permits direct evaluation at arbitrary target times without numerical time stepping. The generator may depend on known physical parameters, as in the machining experiment; parameter dependence and time rescaling are specified with each problem. Nonlinear encoder and decoder maps allow the resulting history-space solution operator to be nonlinear even when latent evolution is linear. The principal comparisons use reconstruction and prediction losses, with physical constraints imposed through compatible encoder, decoder, and generator constructions where applicable. The corresponding weights and any additional losses are specified in the experimental appendices.

Reference trajectories are generated using numerical methods appropriate to each problem, with attention to delay interpolation and propagating derivative discontinuities \cite{shampine2001solving}. For independent test histories, we measure the mean relative history error
\begin{equation}\label{eq:history-error}
    E_{\mathrm{hist}}(t)
    =\frac{1}{n_{\mathrm{test}}}
    \sum_{i=1}^{n_{\mathrm{test}}}
    \frac{\|\widehat X_t^{(i)}-X_t^{(i)}\|_{L^2}}
         {\|X_t^{(i)}\|_{L^2}}.
\end{equation}
Here $L^2$ denotes $L^2(-\tau,0;\R^n)$ for scalar or vector histories, using the Euclidean norm over state components. For spatial fields, $X_t$ is replaced by $U_t$ and the norm is taken in $L^2(\Omega\times(-\tau,0))$. History integrals are evaluated by the trapezoidal rule, and spatial integrals use the grid inner product.  The training losses use the numerical representation norms described for each experiment; they need not coincide with this evaluation metric. Each learned model is trained with three random seeds, with the datasets held fixed across runs. Reported scalar error summaries average over the test histories, the specified target times, and the three training runs. The figures show training seed $0$, with error curves averaged over the test histories.

Some experiments use validation times beyond the interval appearing in the training losses. Their use in model selection or initialization is specified in the corresponding appendix. Later-time prediction therefore refers to evaluation beyond the loss-fitting interval.

\subsection{Linear DDE: learned versus prescribed representations} \label{sub:lineardde}

\begin{figure}[tb]
    \centering
    \includegraphics[width=0.7\linewidth]{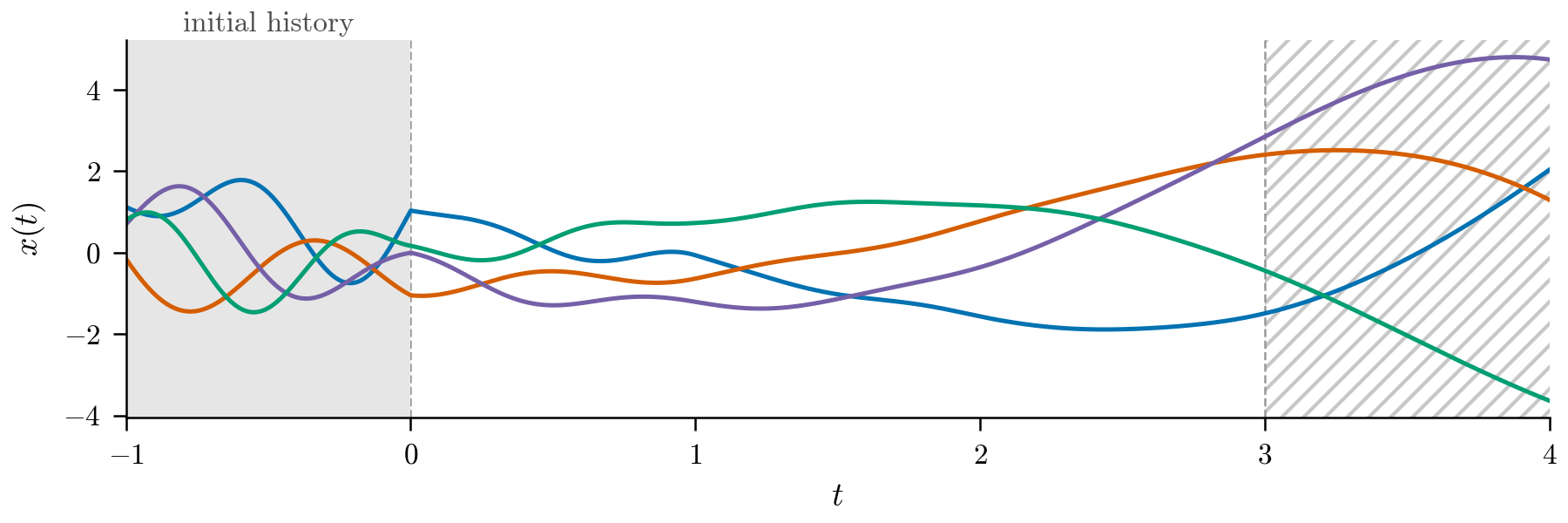}
    \caption{Four test trajectories of \Cref{eq:canonical-dde}, selected so that the initial histories remain visible. The gray interval $[-\tau,0]$ contains the initial histories $X_0=\phi$; the interval $3<t\le4$ lies beyond the training interval. The initial histories generally produce a jump in $x'$ at $t=0$, which propagates into higher derivatives at subsequent multiples of $\tau$.} \label{fig:linear-trajectories}
\end{figure}

We begin with a linear DDE, for which Legendre--tau and a linear DDE Latent Twin share the same encode--evolve--decode structure. This allows us to compare prescribed and learned history representations at the same latent dimension. We consider 
\begin{equation}\label{eq:canonical-dde}
    x'(t)=\alpha x(t)+\beta x(t-\tau), \qquad \alpha=1,\quad \beta=-2,\quad \tau=1.
\end{equation}
Representative trajectories are shown in \Cref{fig:linear-trajectories}. At latent dimension $q=\ell+1$, the two approximations are
\begin{align}
    \Psi_\ell^{\mathrm{Leg}}(t;s,X_s) &= D_\ell^{\mathrm{Leg}}\, \mathrm e^{(t-s)A_\ell^{\mathrm{Leg}}} E_\ell^{\mathrm{Leg}}X_s, \label{eq:legendre-operator}\\[0.5ex]
    \Psi_q(t;s,X_s) &= R_ND\,\mathrm e^{(t-s)A}EP_N(X_s). \label{eq:linear-lt-operator}
\end{align}

Legendre--tau prescribes the polynomial representation and its
coefficient evolution, whereas the DDE Latent Twin learns the encoder $E$, generator $A$, and decoder $D$ from solution histories. With numerical representation at its input and output, Legendre--tau is recovered by a particular choice of these matrices; see \Cref{app:linear}. We compare both methods at latent dimension $q=8$, using $1000$ training and $200$ independent test histories drawn from a family of nonconstant trigonometric polynomials. The DDE Latent Twin receives $65$ equispaced source values, while Legendre--tau uses quadrature of the exact initial function. Predictions start from $s=0$, with training targets in $[0,3]$ and test targets extending to $t=4$. Errors are evaluated using \Cref{eq:history-error}.

\begin{figure}[tb]
    \centering
    \includegraphics[width=0.95\linewidth]
        {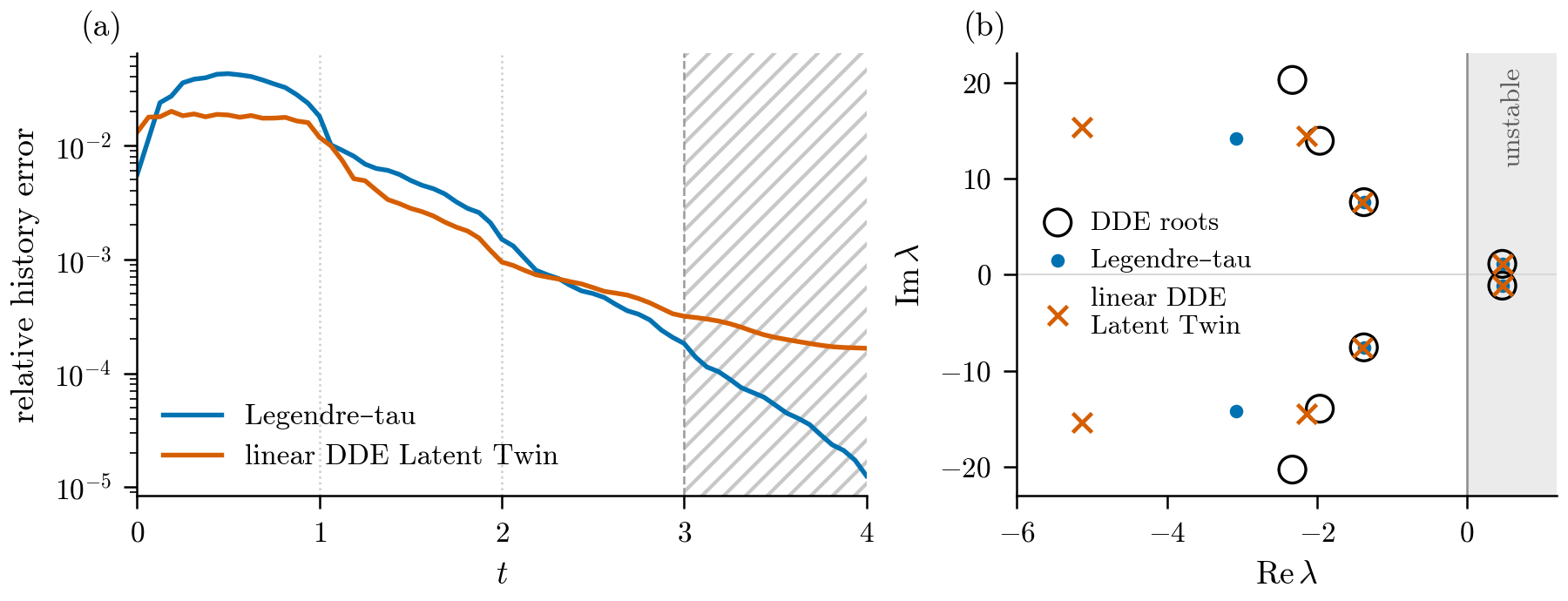}
    \caption{Comparison at latent dimension $q=8$. (a) Mean per-history relative error on $200$ test histories. The DDE Latent Twin is trained on $0\le t\le3$; the interval $3<t\le4$ lies beyond the training interval. Dotted lines mark $t=\tau$ and $t=2\tau$. (b) Characteristic roots $\lambda_k$ (circles) and eigenvalues of $A_\ell^{\mathrm{Leg}}$ (dots) and the learned $A$ (crosses). The shaded region is the unstable half-plane. One conjugate pair of $A_\ell^{\mathrm{Leg}}$ lies outside the window.}
    \label{fig:linear-comparison}
\end{figure}

Averaged over the test histories and target times in $[0,3]$, the relative history error is $0.73\%$ for the DDE Latent Twin and $1.25\%$ for Legendre--tau. The DDE Latent Twin is more accurate over most intermediate times, including windows containing the derivative discontinuity at $t=0$, while Legendre--tau is more accurate near the interval endpoints and beyond the training horizon (\Cref{fig:linear-comparison}). Both generators recover the rightmost characteristic pair, $0.469\pm1.133\mathrm i$, which determines the dominant growth rate and oscillation frequency. The diagnostics in \Cref{app:linear} suggest that the DDE Latent Twin's larger late-time error is primarily due to its history representation rather than errors in these leading eigenvalues, illustrating the distinction between representation and evolution errors in \Cref{thm:lt-error}.

\subsection{Delayed recycling: exact conservation}
\label{sec:recycling}

Here, we examine whether a DDE Latent Twin can preserve a history-dependent conserved quantity while maintaining accurate history predictions. We compare standard and exactly conforming constructions using a closed recycling model in which material leaves a reservoir at rate $ax(t)$ and returns after a fixed delay,
\begin{equation}\label{eq:recycling-dde}
    x'(t)=a\bigl(x(t-\tau)-x(t)\bigr), \qquad a=5,\quad \tau=1.
\end{equation}
The total material in the reservoir and in transit,
\begin{equation}\label{eq:recycling-invariant}
    C(X_t)=X_t(0)+a\int_{-\tau}^{0}X_t(r)\,\mathrm dr,
\end{equation}
is conserved, since $\frac{\mathrm d}{\mathrm dt}C(X_t) =x'(t)+a(x(t)-x(t-\tau))=0$. It determines the limiting equilibrium $\bar x=C(X_0)/(1+a\tau)$ and provides a physical quantity whose preservation can be assessed separately from history prediction accuracy. Initial histories and representative trajectories are described in \Cref{app:recycling}.

We compare a standard DDE Latent Twin with a Physics-conforming DDE Latent Twin using the same network sizes, latent dimension $q=16$, and equally weighted reconstruction and prediction losses. Both use matrix-exponential latent evolution. The conforming construction combines encoder and decoder shifts \cite{chung2026stochastic} with a projected generator to preserve the conserved quantity of the represented source,
\begin{equation}\label{eq:recycling-exact}
    C\bigl(\Psi(t;s,X_s)\bigr) =C\bigl(R_NP_N(X_s)\bigr).
\end{equation}
This identity holds for any network weights, so no conservation penalty is needed and the remaining defect against $C(X_s)$ is solely the source representation error. The construction is given in \Cref{app:recycling}. Training uses $256$ nonconstant positive initial histories and pairs $0\le s\le t\le4$. Testing predicts from $64$ independent initial histories at $s=0$ up to $t=6$.

\begin{figure}[tb]
    \centering
    \includegraphics[width=\linewidth]{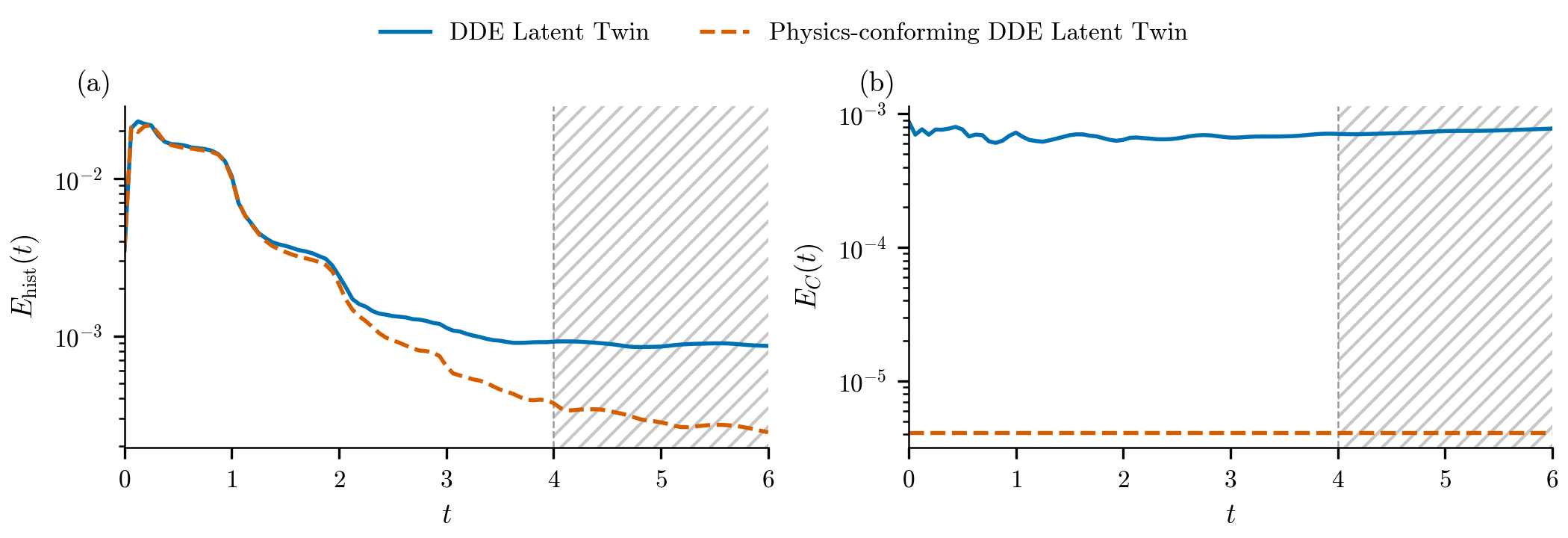}
    \caption{Delayed recycling. Left: mean relative history error $E_{\mathrm{hist}}(t)$. Right: mean relative conservation defect $E_C(t)$ against the exact source quantity $C(X_0)$. Blue and orange curves show the standard and Physics-conforming DDE Latent Twins, respectively. For the conforming twin, the conservation defect equals the fixed source representation error. Curves average over $64$ test histories predicted from $s=0$. The interval $4<t\le6$ lies beyond the interval used to fit network weights.}
    \label{fig:recycling-summary}
\end{figure}

We evaluate history accuracy using \Cref{eq:history-error} and conservation using the mean relative defect
\begin{equation}\label{eq:recycling-conservation-error}
    E_C(t)=\frac{1}{n_{\mathrm{test}}} \sum_{i=1}^{n_{\mathrm{test}}} \frac{|C(\widehat X_t^{(i)})-C(X_0^{(i)})|}{|C(X_0^{(i)})|}.
\end{equation}
Averaged over the test histories and target times in $[0,4]$, the history errors are $0.58\%$ for the standard DDE Latent Twin and $0.54\%$ for the Physics-conforming DDE Latent Twin; on $4<t\le6$, they are $0.088\%$ and $0.029\%$, respectively (\Cref{fig:recycling-summary}). The conservation defect is approximately $7\times10^{-4}$ for the standard DDE Latent Twin and $4.1\times10^{-6}$ for the Physics-conforming DDE Latent Twin. For the latter, it equals the source spline representation error and is constant in time. The same conservation identity holds for a Gaussian pulse outside the training family, described together with representative trajectory predictions in \Cref{app:recycling}. These results show that a history-dependent conserved quantity can be preserved by construction while maintaining, and in this example improving, history prediction accuracy.

\subsection{Mackey--Glass: nonlinear delayed dynamics}
\label{sec:mackey-glass}

We use the Mackey--Glass equation to examine the accuracy and computational cost of learning nonlinear history-space solution operators. The equation \cite{mackey1977oscillation}
\begin{equation}\label{eq:mackey-glass}
    x'(t) = \frac{\beta x(t-\tau)}{1+x(t-\tau)^n} -\gamma x(t), \qquad \beta=0.2,\quad \gamma=0.1,\quad n=10,
\end{equation}
models delayed feedback in blood-cell production. We consider $\tau=6$ and $\tau=17$, corresponding to periodic and chaotic parameter regimes, respectively. The DDE Latent Twin uses nonlinear encoder and decoder networks, latent dimension $q=32$, and matrix-exponential evolution $m_{s\to t}(z)=\mathrm e^{(t-s)A/\tau}z$. We compare it with a DeepONet \cite{lu2021learning}, a Neural DDE adapted from \citet{zhu2021neural}, and extended dynamic mode decomposition (EDMD) on delay coordinates \citep{tu2014on, williams2015data}. The DeepONet directly predicts history values, the Neural DDE learns a delayed vector field and integrates it, and EDMD advances a dictionary of history features using a fitted Koopman matrix. All methods use the same $256$ training trajectories, with settings selected on $64$ independent validation histories. Network training and EDMD fitting use only data through $4\tau$. Testing predicts from $64$ independent initial histories at $s=0$ up to $t=6\tau$. The Neural DDE additionally receives the two-argument structure $f(x(t),x(t-\tau))$ of the vector field. The representations, model selection, and numerical settings are described in \Cref{app:mackey-glass}.

\begin{figure}[tb]
    \centering
    \includegraphics[width=0.95\linewidth]{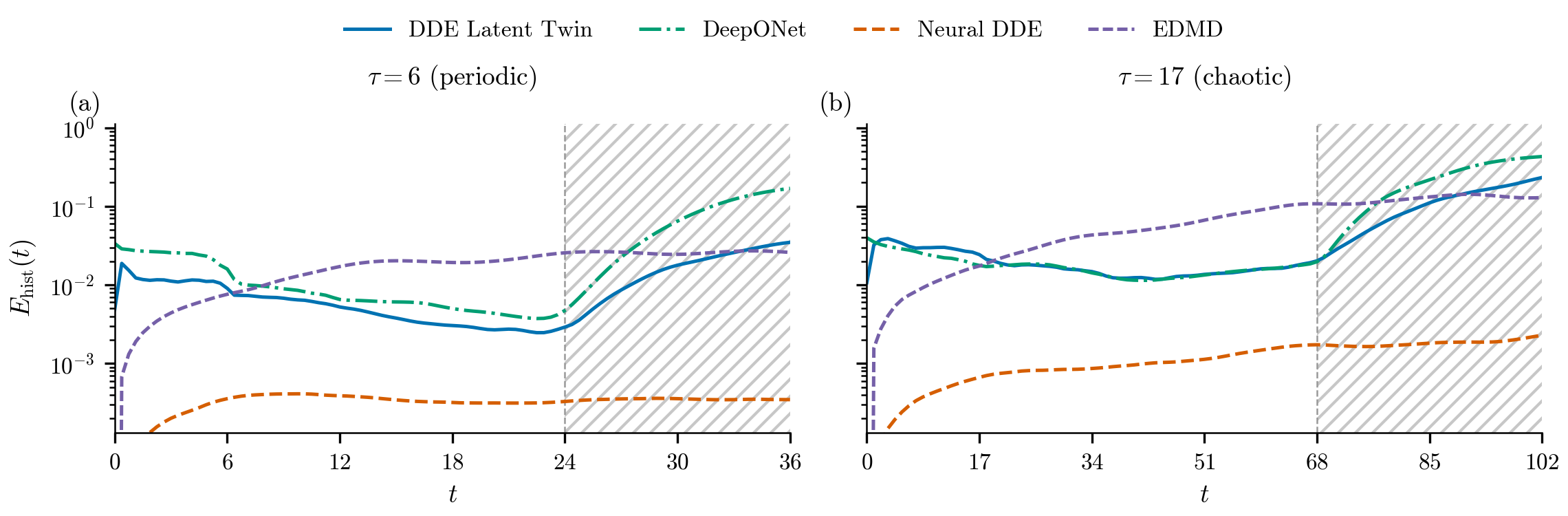}
    \caption{Mean relative history error $E_{\mathrm{hist}}(t)$ for the Mackey--Glass equation with $\tau=6$ (left) and $\tau=17$ (right). Predictions start from independent initial histories at $s=0$. The interval $4\tau<t\le6\tau$ lies beyond the times used to fit the models.} \label{fig:mg-comparison}
\end{figure}

Over the training interval, the DDE Latent Twin's mean relative history errors are $0.67\%$ for $\tau=6$ and $2.0\%$ for $\tau=17$. These are comparable to or smaller than those of the DeepONet and smaller than those of EDMD. On $4\tau<t\le6\tau$, the errors increase to $1.8\%$ and $10.2\%$, respectively, while remaining below those of the DeepONet (\Cref{fig:mg-comparison}). The larger increase for $\tau=17$ illustrates the difficulty of prediction beyond the training interval in the chaotic regime. The Neural DDE gives the most accurate predictions, with errors of $0.030\%$ and $0.11\%$ within the training interval. For this scalar problem, learning the delayed vector field therefore provides a particularly effective use of the available structural information.

\begin{figure}[tb]
    \centering
    \includegraphics[width=0.95\linewidth]{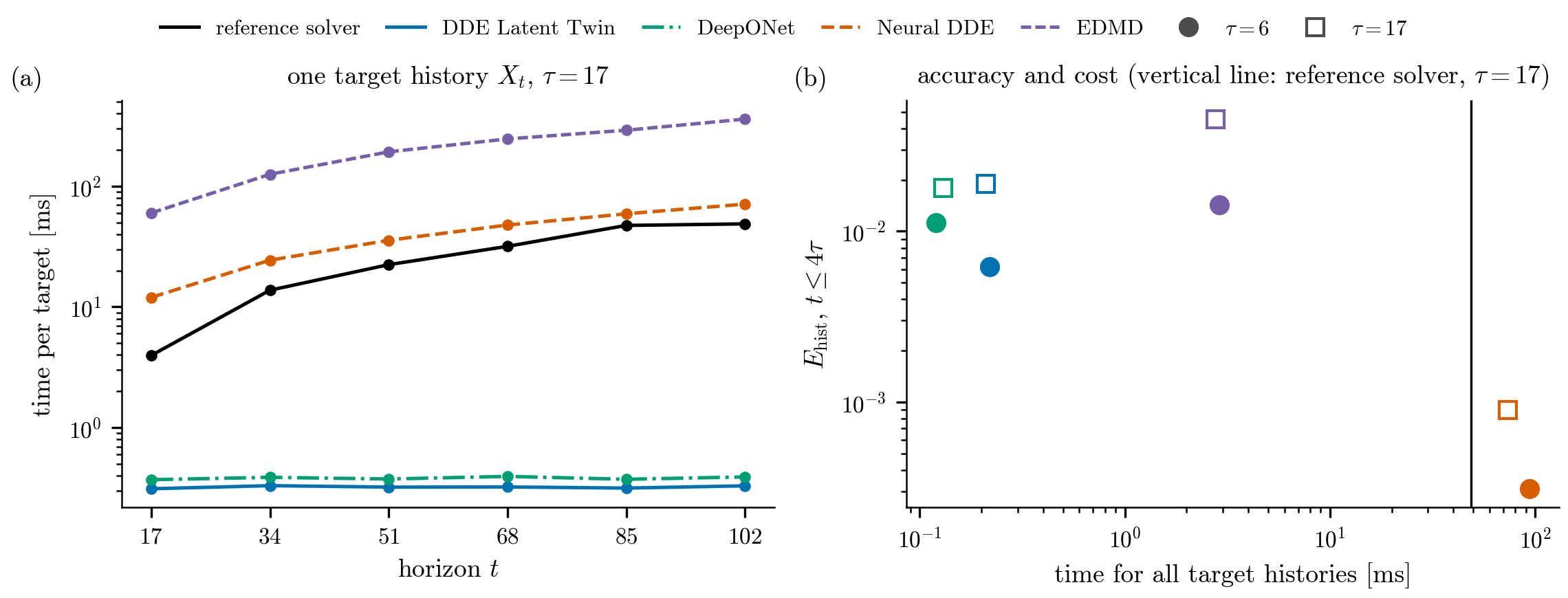}
    \caption{Prediction cost for the Mackey--Glass equation. Left: evaluation time for one target history $X_t$ against the prediction horizon, with $\tau=17$. The reference solver, Neural DDE, and iterated EDMD advance through intermediate times; the DDE Latent Twin and DeepONet evaluate directly. Right: mean relative history error over $[0,4\tau]$ against the time required to return all $97$ target histories for one new initial history. Filled circles denote $\tau=6$ and open squares denote $\tau=17$. Direct-query timings use precomputed operators; their preparation cost is excluded. The vertical line marks the reference-solver time for $\tau=17$.}
    \label{fig:mg-timing}
\end{figure}

Direct history prediction offers a complementary computational advantage (\Cref{fig:mg-timing}). For $\tau=17$, evaluating all $97$ target histories for one new initial history takes $0.21$\,ms for the DDE Latent Twin when the latent matrix exponentials are precomputed, or $7.7$\,ms when they are recomputed, compared with $73$\,ms for the Neural DDE on one CPU thread. The precomputed operators can be reused across initial histories queried at the same target times. Batching reduces the timing difference, and the DeepONet with precomputed trunk evaluations is faster than the twin. These results demonstrate accurate nonlinear history prediction through direct latent evolution, with better temporal extrapolation than the DeepONet in this comparison, while identifying the accuracy advantage of learning and integrating the delayed vector field.

\subsection{Machining chatter: stability prediction} \label{sec:chatter}

We examine whether a DDE Latent Twin trained on vibration histories can predict the onset of machining chatter at new operating conditions. In a turning process, a cutting tool removes material from a rotating workpiece. The cutting force depends on the surface left by the previous revolution, introducing delayed feedback. We consider the dimensionless model \cite{insperger2007state}
\begin{equation}\label{eq:chatter-dde}
    x''(t)+2\zeta x'(t)+x(t) =\kappa\bigl(x(t-\tau)-x(t)\bigr), \qquad \tau=\frac{2\pi}{\Omega/\omega_n},
\end{equation}
where $x$ is the displacement from steady cutting, $\zeta=0.02$ is the damping ratio, $\kappa$ is the dimensionless depth of cut, and $\Omega/\omega_n$ is the relative spindle speed. The boundary separating decaying and growing vibrations forms the stability lobe diagram. Recovering this boundary tests whether a learned history-space solution operator captures the qualitative effect of changing operating conditions.

The DDE Latent Twin encodes the displacement--velocity history $X_t(r)=(x(t+r),x'(t+r))$ using linear encoder and decoder maps with latent dimension $q=24$. Its matrix-exponential evolution has a generator depending affinely on $\tau^{-1}$ and $\kappa$. The largest real part of the generator's eigenvalues provides the predicted growth rate, reducing stability classification to a small eigenvalue problem. Training uses four initial histories at each of $128$ operating points, with settings selected using trajectory errors at $32$ validation points. No stability labels are used to train or select the twin. Testing uses $32$ independent operating points, with predictions through $t=90$. Training losses use targets through $t=60$, while the SVD initialization uses training snapshots through $t=90$; see \Cref{app:chatter}. We compare with a Neural DDE that learns the delayed vector field and integrates it. Reference stability calculations, the sampled operating points, and numerical settings are given in \Cref{app:chatter}.

\begin{figure}[tb]
    \centering
    \includegraphics[width=0.7\linewidth]
        {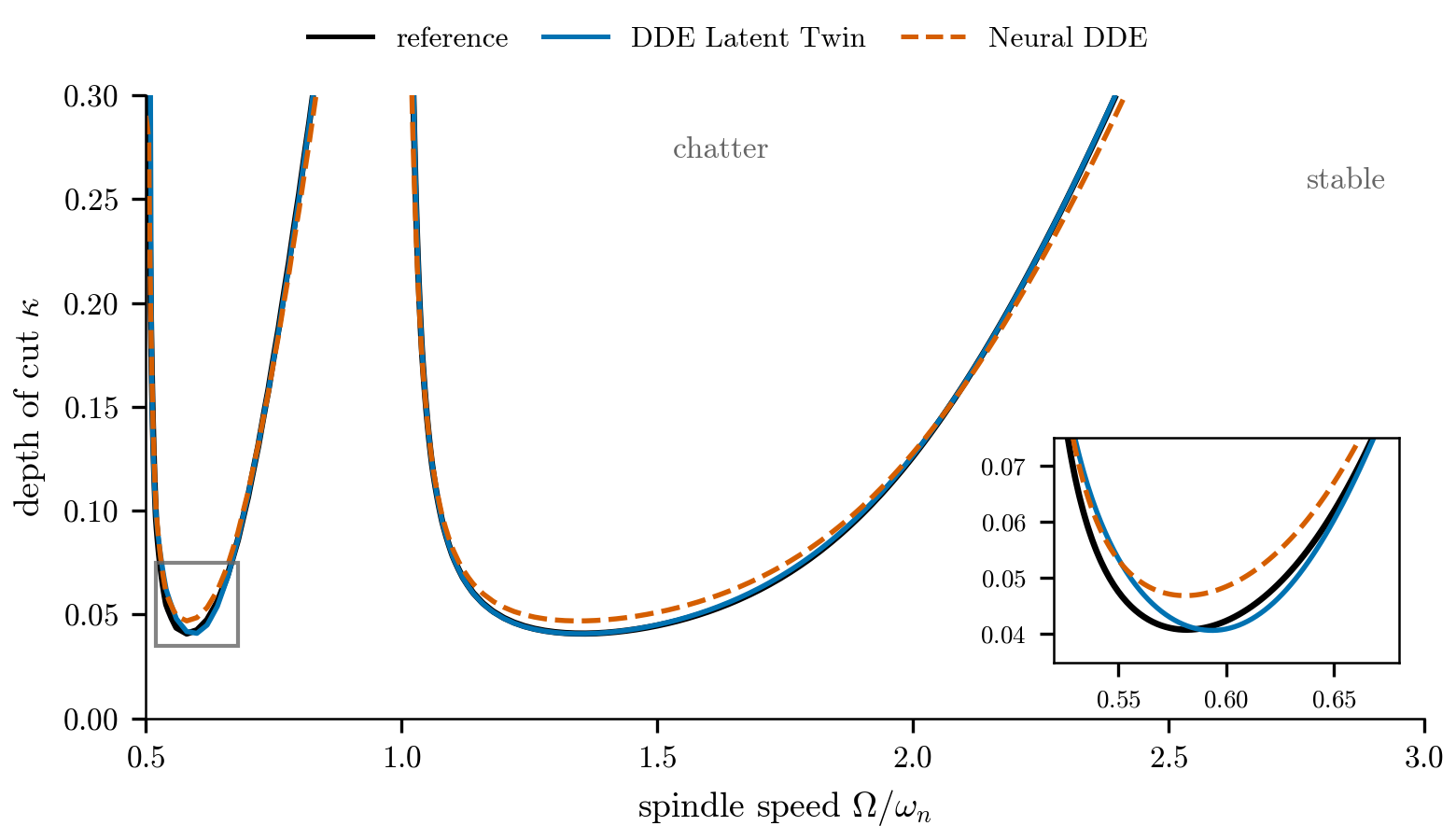}
    \caption{Stability boundaries of the machining model,
    defined by zero growth rate.
    Curves show the reference boundary (black),
    the DDE Latent Twin with latent dimension $q=24$,
    and the Neural DDE.
    The twin's growth rate is the largest real part
    of its learned generator's eigenvalues.
    The inset enlarges the boxed region near
    the minimum of the left lobe.}
    \label{fig:chatter-lobes}
\end{figure}

The DDE Latent Twin's mean history errors are $4.3\%$ on $[0,60]$ and $3.4\%$ on $(60,90]$, compared with $7.1\%$ and $36\%$ for the Neural DDE. The learned generator also reproduces the stability lobes (\Cref{fig:chatter-lobes}). In the displayed run, the twin misclassifies $11$ of $9576$ operating points on the fine stability grid, approximately $0.1\%$, compared with $1.0\%$ for the Neural DDE. At a smaller latent dimension $q=12$, a DDE Latent Twin initialized from Legendre--tau achieves a classification error of $0.3\%$ after training, compared with $3.1\%$ for the classical Legendre--tau approximation at the same dimension. These results show that training on finite-time vibration histories can yield a compact model that predicts both the histories and the onset of chatter at unseen operating conditions, without stability labels.

\subsection{Spatial delayed recycling: compression and conservation}
\label{sec:recycling2d}

We extend the recycling experiment to a spatially distributed system to examine history compression and conservation for large field histories. Material diffuses on $\Omega=(0,1)^2$ and returns after a fixed delay,
\begin{equation}\label{eq:recycling2d}
    \partial_tu(x,t) =D\Delta u(x,t) +a\bigl(u(x,t-\tau)-u(x,t)\bigr), \qquad x\in\Omega,
\end{equation}
with homogeneous Neumann boundary conditions, $D=0.003$, $a=5$, and $\tau=1$. The history state is the space--time field $U_t(x,r)=u(x,t+r)$, $r\in[-\tau,0]$. The no-flux boundary condition ensures conservation of the total material in the domain and in transit,
\begin{equation}\label{eq:recycling2d-invariant}
    C(U_t) =\int_\Omega U_t(x,0)\,\mathrm dx +a\int_{-\tau}^{0}\int_\Omega U_t(x,r)\,\mathrm dx\,\mathrm dr.
\end{equation}
The initial histories are moving deposits: two to four Gaussian spots of material travel along straight paths during $[-\tau,0]$, so that the delayed return term reintroduces material along these paths for $t\in[0,\tau]$.

On a $128\times128$ spatial grid with $65$ history nodes, one history contains $1{,}064{,}960$ sampled values. Spatial compression uses a truncated singular value decomposition (SVD) of the training snapshot matrix, expressed in the cosine basis. The constant spatial mode is retained explicitly, and the leading $127$ right singular vectors of the nonconstant modal coefficients provide the remaining spatial modes. Together with $20$ temporal spline coefficients per mode, this gives $2{,}560$ coefficients, which an affine encoder maps to $q=512$ latent coordinates. The SVD basis is constructed exclusively from training trajectory snapshots with $t\le4$. We compare standard and Physics-conforming DDE Latent Twins using the primary training losses. The spatial mean satisfies the scalar recycling equation of \Cref{sec:recycling}, and its history determines $C(U_t)$. The same conforming construction therefore preserves the conserved quantity of the represented source for any network weights. Training uses $256$ initial field histories and pairs $0\le s\le t\le4$, with the number of spatial modes and the latent dimension selected on $64$ validation histories. Testing predicts from $64$ independent initial histories at $s=0$ up to $t=6$. Errors are evaluated using \Cref{eq:history-error}. The numerical construction and dimension study are described in \Cref{app:recycling2d}.

\begin{figure}[tb]
    \centering
    \includegraphics[width=0.85\linewidth]{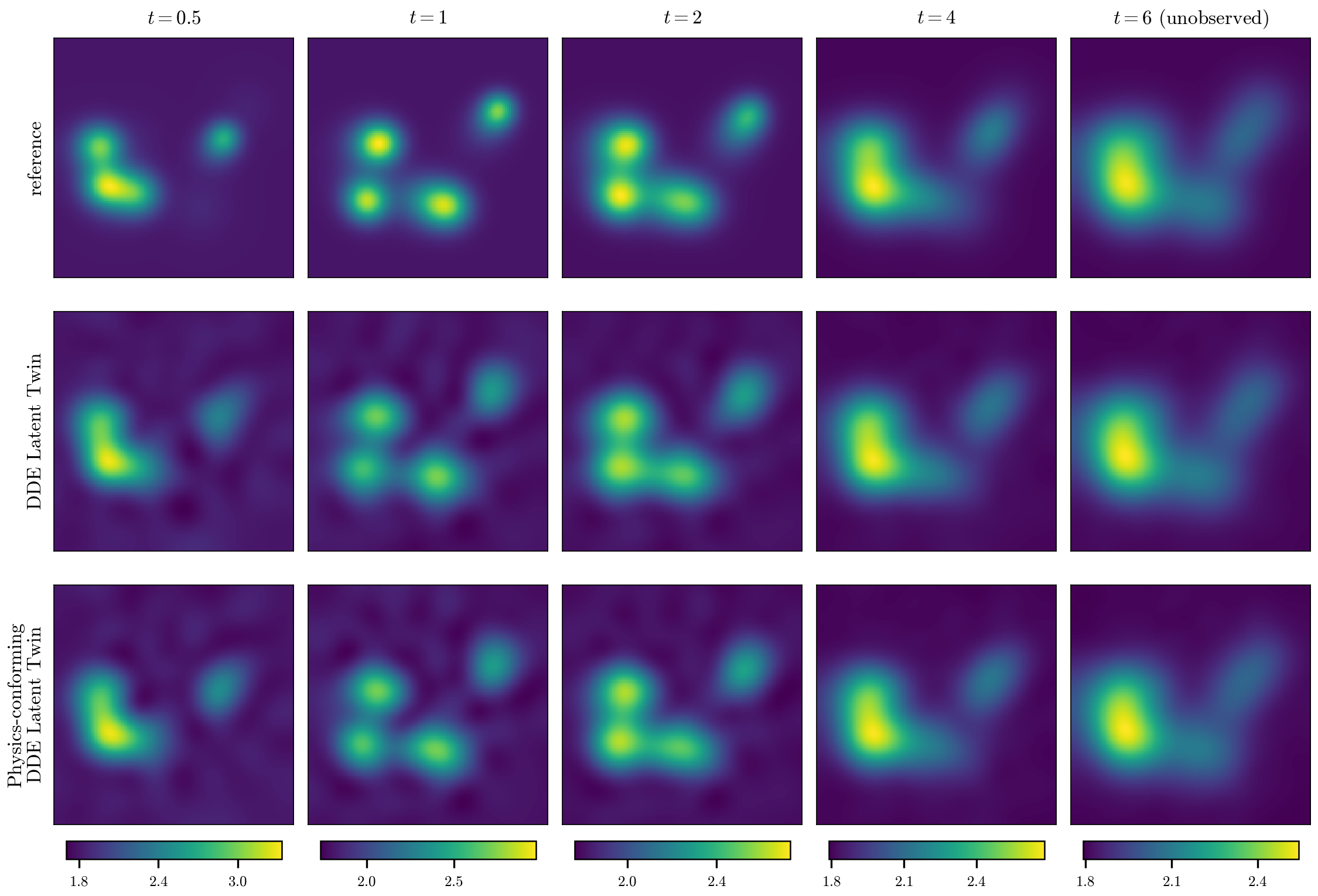}
    \caption{Reference and predicted fields for an unseen initial history. Rows contain the reference solution and predictions from the standard and Physics-conforming DDE Latent Twins; columns correspond to $t=0.5,1,2,4,6$. Predictions start from $s=0$, with spatial basis construction and network training restricted to data through $t=4$.} \label{fig:recycling2d-predictions}
\end{figure}

\begin{figure}[tb]
    \centering
    \includegraphics[width=0.95\linewidth]{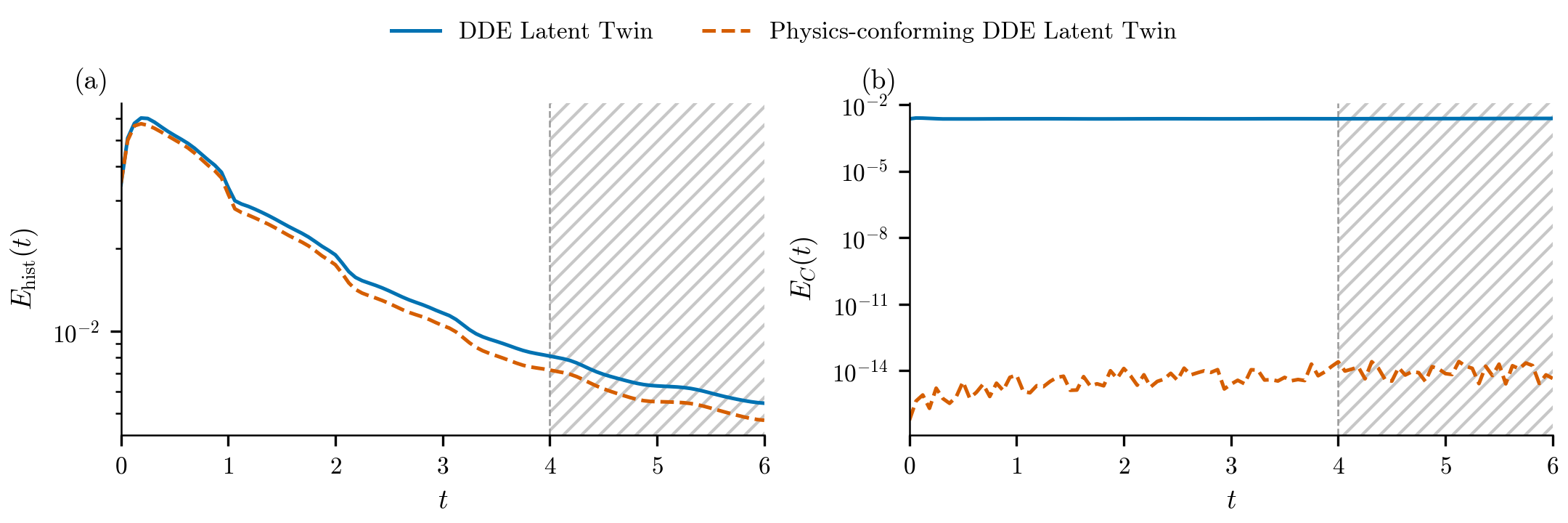}
    \caption{Spatial delayed recycling. (a) Mean relative space--time history error. (b) Relative conservation defect against the conserved quantity of the represented source history. The interval $4<t\le6$ lies beyond the times used for spatial basis construction and network training.} \label{fig:recycling2d-errors}
\end{figure}

The mean history errors on $[0,4]$ are $2.5\%$ for the standard DDE Latent Twin and $2.3\%$ for the Physics-conforming DDE Latent Twin; on $4<t\le6$, they are $0.66\%$ and $0.56\%$, respectively. The conforming construction has smaller mean errors across all tested combinations of spatial and latent dimensions. Representative field predictions are shown in \Cref{fig:recycling2d-predictions}, with history errors and conservation defects in \Cref{fig:recycling2d-errors}. The Physics-conforming DDE Latent Twin preserves the conserved quantity of the represented source to round-off, with relative defects below $10^{-13}$ throughout $[0,6]$, whereas the standard DDE Latent Twin has defects up to $1.3\times10^{-2}$. Against the reference value $C(U_0)$, the conforming twin's maximum relative defect is $3.3\times10^{-8}$, equal up to round-off to the source representation error. Additional tests with smooth random initial fields outside the training family are reported in \Cref{app:recycling2d}; prediction errors increase, while conservation of the represented source quantity persists. These results demonstrate accurate history prediction and conservation by construction after substantial spatial and temporal compression.

\subsection{Delayed wave equation: energy conformity}
\label{sec:wave2d}

We examine whether a DDE Latent Twin can enforce physical energy inequalities while predicting delayed wave dynamics in both decaying and growing regimes. We consider a membrane with instantaneous and delayed velocity feedback \cite{nicaise2006stability},
\begin{equation}\label{eq:wave2d}
    u_{tt}(x,t) =c^2\Delta u(x,t)-\mu_1u_t(x,t) -\mu_2u_t(x,t-\tau), \qquad x\in\Omega=(0,1)^2,
\end{equation}
with homogeneous Dirichlet boundary conditions, $c=0.5$, $\mu_1=0.5$, and $\tau=1$. For sufficiently regular histories $U_t(x,r)=u(x,t+r)$, an associated energy is
\begin{equation}\label{eq:wave-energy}
        E(U_t) =\frac12\int_\Omega \bigl(u_t(x,t)^2+c^2|\nabla u(x,t)|^2\bigr) \,\mathrm dx +\frac{\xi}{2} \int_{-\tau}^{0}\int_\Omega |\partial_rU_t(x,r)|^2\,\mathrm dx\,\mathrm dr.
\end{equation}
For $\mu_2=0.3$, choosing $\xi=0.5$ makes this energy nonincreasing. We also consider $\mu_2=0.8$, where characteristic roots confirm growing modes. With $\xi=0.8$, the energy satisfies $E(U_t)\le\mathrm e^{2\omega(t-s)}E(U_s)$, where $\omega=\mu_2-\mu_1=0.3$. The two regimes therefore test conformity to energy decay and to a bound permitting growth.

We compare standard and Physics-conforming DDE Latent Twins with latent dimension $q=256$ and matrix-exponential evolution. Let $E_N$ denote the energy evaluated using the spatial discretization and spline representation. The conforming construction combines energy-compatible encoder and decoder maps with a constrained generator, giving
\begin{equation}\label{eq:wave-discrete-bound}
    E_N\bigl(\Psi(t;s,U_s)\bigr) \le \mathrm e^{2\omega(t-s)} E_N(R_NP_NU_s),
\end{equation}
with $\omega=0$ in the stable regime and $\omega=0.3$ in the unstable regime. In the stable case, reconstructed energy is also nonincreasing with target time. These properties hold by construction and concern the energy of the numerical reconstruction. Each regime uses $256$ training, $64$ validation, and $64$ independent test histories. Training pairs satisfy $0\le s\le t\le4$; testing predicts from $s=0$ up to $t=6$ in the stable regime and $t=12$ in the unstable regime. The energy construction, numerical settings, and representative field predictions are given in \Cref{app:wave2d}.

\begin{figure}[tb]
    \centering
    \includegraphics[width=0.95\linewidth]{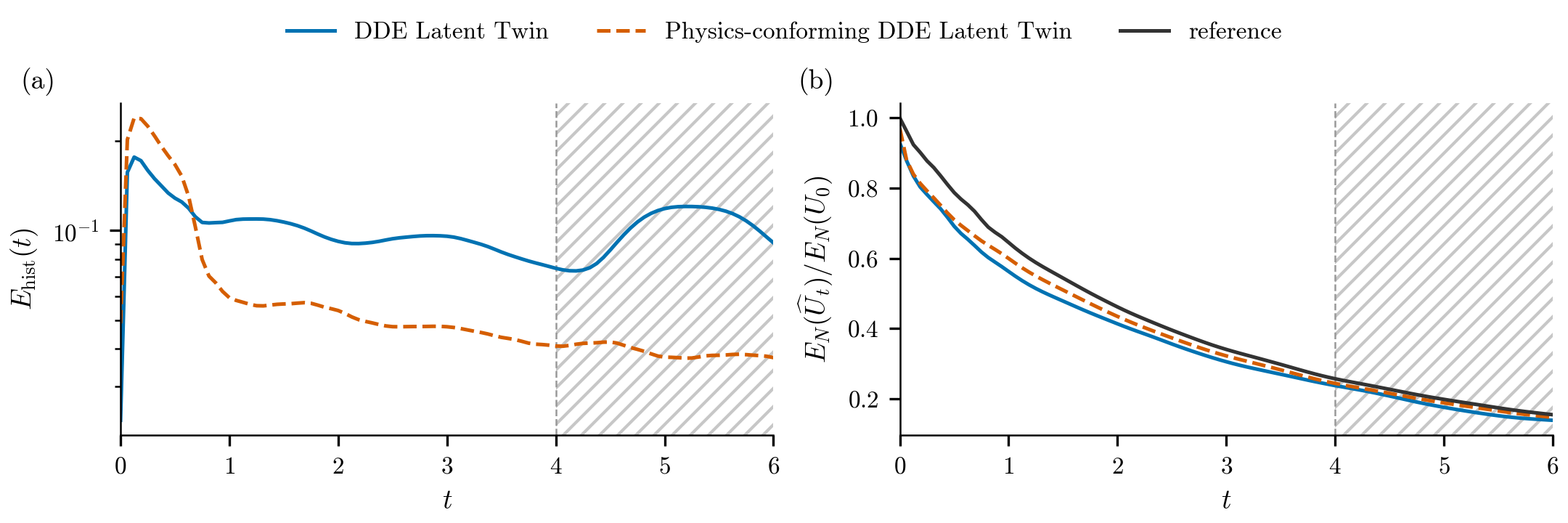}
    \includegraphics[width=0.95\linewidth]{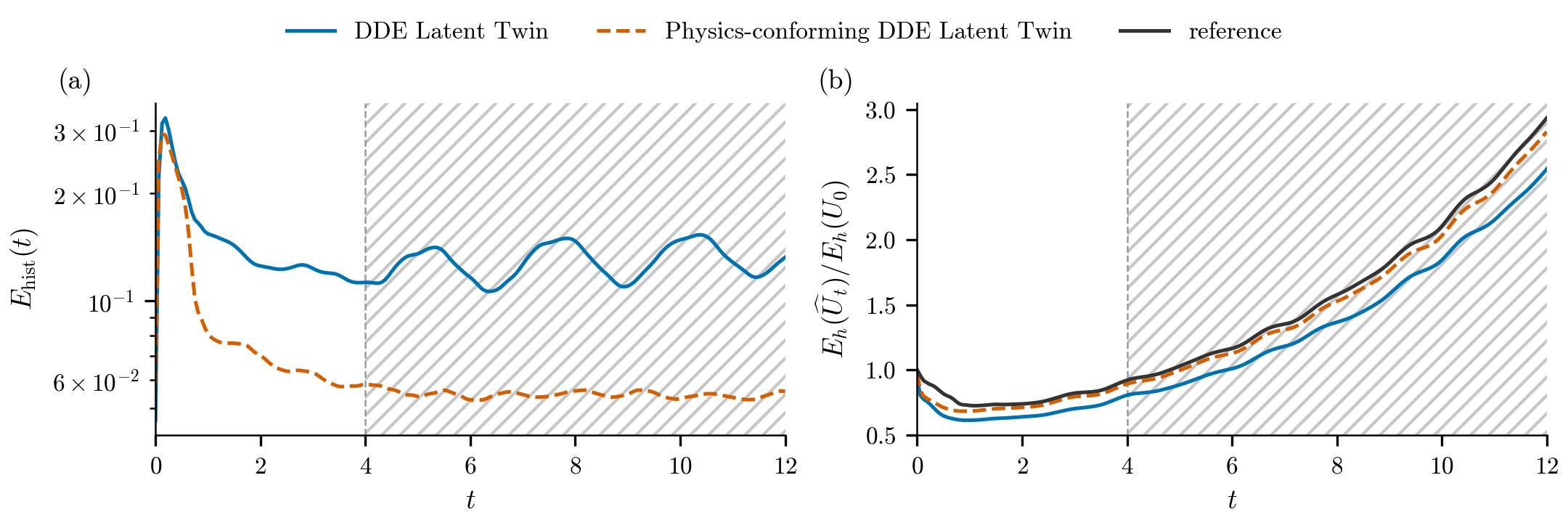}
    \caption{Delayed wave equation in the stable regime $\mu_2=0.3$ (top) and unstable regime $\mu_2=0.8$ (bottom). Left: mean relative space--time history error. Right: mean per-history ratio of reconstructed energy to the represented source energy. Reference energies use the same spatial discretization and spline representation. Predictions start from $s=0$; training uses only target times through $t=4$.} \label{fig:wave-energy-errors}
\end{figure}

The Physics-conforming DDE Latent Twin's mean history errors on $(4,6]$ in the stable regime and $(4,12]$ in the unstable regime are $3.8\%$ and $4.5\%$, respectively, compared with $10.1\%$ and $11.2\%$ for the standard DDE Latent Twin. The energy curves in \Cref{fig:wave-energy-errors} show nonincreasing reconstructed energy in the stable regime and reproduce the growing energy in the unstable regime. In the stable comparison, both constructions use dissipative latent generators, but only the conforming construction guarantees dissipation after decoding. This experiment demonstrates how compatibility between the history representation and latent evolution can enforce energy structure while maintaining accurate predictions beyond the training interval.

\section{Discussion and conclusions}
\label{sec:discussion}

We introduced DDE Latent Twins, a scientific machine learning approach for learning finite-time solution operators on history spaces. The framework combines compact history representations with directly evaluated latent evolution, enabling prediction of complete future histories without numerical time stepping during inference. Our analysis separates discretization, reconstruction, and latent evolution errors and identifies compatibility conditions that connect latent constraints to physical structure. Six numerical experiments demonstrate accurate history prediction, efficient direct queries, recovery of machining stability boundaries, and compression of large sampled field histories. The conforming constructions further show that history-dependent conservation laws and energy inequalities can be enforced by design within the learned solution operator.

Future work will develop adaptive history representations and nonlinear latent maps to improve prediction in chaotic regimes and spatial systems with richer active dynamics. Incorporating history-shift consistency directly into the architecture provides another opportunity to exploit the structure of delayed evolution. Extensions to sparse or noisy observations, multiple or state-dependent delays, and stochastic delayed dynamics would broaden the applicability of the framework to prediction, control, and uncertainty quantification for systems with memory.

\printbibliography

\appendix

\section{Legendre--tau approximation of DDE histories} \label{app:legendre}

We summarize the Legendre--tau construction used in the numerical comparisons; its derivation and convergence analysis for linear retarded equations are given by \citet{ito1986legendre}. Let $L_j$ denote the Legendre polynomial of degree $j$ on $[-1,1]$ and set $P_j(r)=L_j(1+2r/\tau)$. The approximate history is
\begin{equation}\label{eq:legendre-appendix}
    X_t^{(\ell)}(r) =\sum_{j=0}^{\ell}a_j(t)P_j(r), \qquad r\in[-\tau,0],
\end{equation}
with $a_j(t)\in\R^n$ and coefficient-space dimension $q=n(\ell+1)$. The initial encoding projects the lower coefficients and matches the source endpoint:
\begin{equation}\label{eq:legendre-encoding}
    \begin{aligned}
        a_j(s) &=\tfrac{2j+1}{\tau} \int_{-\tau}^{0}X_s(r)P_j(r)\,\mathrm dr, &&j=0,\ldots,\ell-1,\\
        a_\ell(s) &=X_s(0)-\sum_{j=0}^{\ell-1}a_j(s).
    \end{aligned}
\end{equation}
Thus, $X_s^{(\ell)}(0)=X_s(0)$. We denote this fixed linear encoding by $E_\ell^{\mathrm{Leg}}$ and the polynomial reconstruction by $D_\ell^{\mathrm{Leg}}$.

Coefficient evolution is obtained by requiring the transport residual $\partial_tX_t^{(\ell)}-\partial_rX_t^{(\ell)}$ to be orthogonal to $P_0,\ldots,P_{\ell-1}$ and imposing the DDE at $r=0$. For a linear autonomous DDE, these conditions give
\begin{equation}\label{eq:legendre-coefficient-ode}
    \dot a(t)=A_\ell^{\mathrm{Leg}}a(t), \qquad a(t)=\mathrm e^{(t-s)A_\ell^{\mathrm{Leg}}}a(s).
\end{equation}
The resulting approximation therefore has the encode--evolve--decode form in \Cref{eq:legendre-operator}. Its encoder, generator, and decoder are prescribed by the classical construction, whereas the linear DDE Latent Twin learns the corresponding matrices. Both coefficient evolutions are evaluated by matrix exponentials in our comparison. Quadrature and polynomial degree are specified in \Cref{app:linear}.

\section{Numerical experiment details} \label{app:numerics}

\subsection{Linear DDE} \label{app:linear}

Initial histories are random trigonometric polynomials
\[
    \phi(r) = c_0+\sum_{k=1}^{3} \bigl(a_k\cos(k\pi r/\tau)+b_k\sin(k\pi r/\tau)\bigr), \qquad r\in[-\tau,0],
\]
with independent $c_0\sim\mathcal N(0,1)$ and $a_k,b_k\sim\mathcal N(0,k^{-2})$. We draw $1000$ training and $200$ test histories independently. Reference solutions use the method of steps with DOP853, relative tolerance $10^{-10}$, and absolute tolerance $10^{-12}$, restarting at multiples of $\tau$. Histories contain $65$ equispaced nodes. Training predicts from $s=0$ at the $49$ times $t_k=k/16$, $k=0,\ldots,48$; testing extends to $t=4$.

Legendre--tau uses degree $\ell=q-1$ and the coefficient evolution derived in \Cref{app:legendre}. Its first $q-1$ initial coefficients are computed by $64$-point Gauss--Legendre quadrature of the exact initial function, and the last coefficient is chosen to match $\phi(0)$. The DDE Latent Twin instead receives the equispaced nodal values. With numerical reconstruction at the input and output, the classical approximation is recovered within the linear twin by choosing
\[
    E=E_\ell^{\mathrm{Leg}}R_N,\qquad A=A_\ell^{\mathrm{Leg}},\qquad D=P_ND_\ell^{\mathrm{Leg}}.
\]
This inclusion concerns a common numerical representation; the quadrature-based comparator has access to the exact initial function.

For the DDE Latent Twin, $q=8$ and the encoder and decoder are initialized by proper orthogonal decomposition, $E=U^\top$ and $D=U$, where $U$ contains the leading left singular vectors of the training history snapshots. A dynamic mode decomposition fit $z_{t+\Delta t}\approx Mz_t$, with $\Delta t=1/16$, initializes $A=\log(M)/\Delta t$. All matrices are then optimized jointly by L-BFGS, with at most $2000$ iterations, history size $50$, and a strong Wolfe line search. Reconstruction and prediction losses have equal weights and are evaluated as nodal mean-squared errors over the full training set. Reconstruction uses all target histories, while prediction is from the initial history.

The characteristic roots are computed as $\lambda_k=\alpha+\tau^{-1} W_k(\beta\tau\mathrm e^{-\alpha\tau})$, where $W_k$ denotes a Lambert $W$ branch \cite{corless1996lambert}. To assess the effect of spectral error, we replace the learned dominant eigenvalue pair by the exact pair, keeping the eigenvectors and remaining eigenvalues fixed. The prediction errors at $t=3.5$ and $t=4$ are unchanged to two significant digits. For the dominant root $\lambda_*$, the learned autoencoder reconstructs the history profile $r\mapsto\mathrm e^{\lambda_*r}$ with relative error $6.9\times10^{-5}$, whereas its best approximation in the Legendre decoder space has error $2.5\times10^{-9}$. These diagnostics suggest that the larger late-time error of the DDE Latent Twin is primarily associated with its history representation rather than its dominant eigenvalues.

\subsection{Delayed recycling}
\label{app:recycling}

\begin{figure}[tb]
    \centering
    \includegraphics[width=0.7\linewidth]{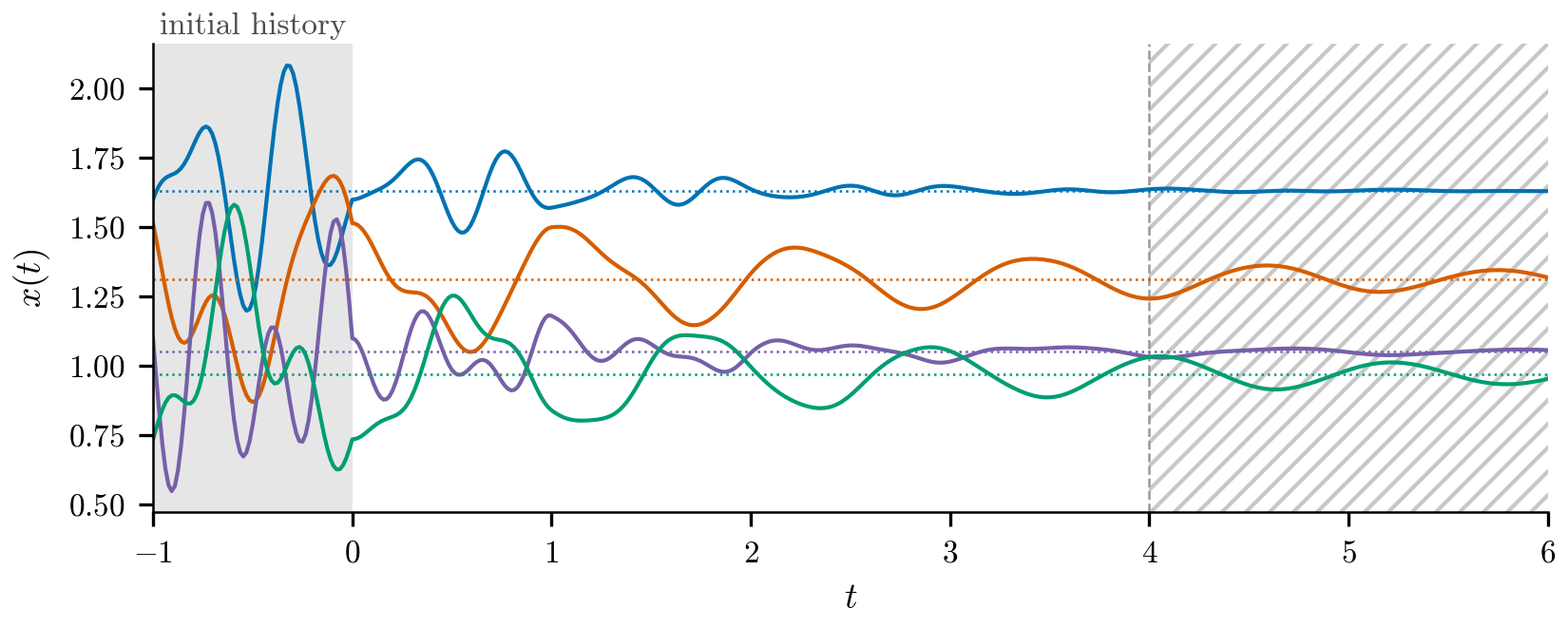}
    \caption{Four training trajectories of \Cref{eq:recycling-dde} with $a=5$ and $\tau=1$. The gray interval $[-\tau,0]$ contains the initial histories, and dotted lines mark the equilibria $C(\phi)/(1+a\tau)$. Training pairs satisfy $0\le s\le t\le4$; the interval $4<t\le6$ lies beyond the interval used to fit network weights.}
    \label{fig:recycling-data}
\end{figure}

Initial histories are positive trigonometric polynomials
\[
    \phi(r)=c+\sum_{k=1}^{3}A_k\sin(2\pi kr/\tau+p_k),
    \qquad r\in[-\tau,0],
\]
with $c\sim\mathcal U(1,2)$, independent uniform phases $p_k\in[0,2\pi]$, and Gaussian amplitudes proportional to $1/k$, rescaled so that $\sum_k|A_k|\le0.8c$. Their conserved quantity is known exactly, $C(\phi)=\phi(0)+a\tau c$. \Cref{fig:recycling-data} illustrates four training trajectories and their limiting equilibria. Reference solutions use the method of steps with DOP853, relative tolerance $10^{-10}$, and absolute tolerance $10^{-12}$. Training pairs are sampled on a grid with spacing $1/64$, first drawing the gap $t-s$ uniformly from the grid values in $[0,4]$ and then drawing an admissible source time uniformly.

Histories are sampled at $65$ equispaced nodes. The operator $P_N$ fits a clamped cubic spline with $20$ coefficients by least squares, and $R_N$ reconstructs the corresponding history. The conserved quantity is evaluated exactly on this spline. Both Latent Twins use encoder and decoder networks with two hidden $\tanh$ layers of width $64$ and a dissipative latent generator, formed from a skew-symmetric part and a negative semidefinite part. For the conforming construction, $C_{\Z}$ is the mean of the latent coordinates, rescaled using the mean and standard deviation of the training initial-history conserved quantities. The encoder output is shifted uniformly so that $C_{\Z}(e(P_NX_s))=C(R_NP_NX_s)$. The generator is projected onto the subspace of zero-mean latent vectors, preserving the latent mean and retaining dissipativity. Finally, the decoder coefficients are shifted uniformly so that $C(R_Nd(z))=C_{\Z}(z)$. Since the B-splines form a partition of unity, this correction adds a constant to the reconstructed history. Together, these modifications give
\[
    C\bigl(\Psi(t;s,X_s)\bigr)
    =C_{\Z}(\widehat z_t)
    =C_{\Z}(z_s)
    =C(R_NP_NX_s),
\]
establishing \Cref{eq:recycling-exact} independently of the network weights.

\begin{figure}[tb]
    \centering
    \includegraphics[width=\linewidth]{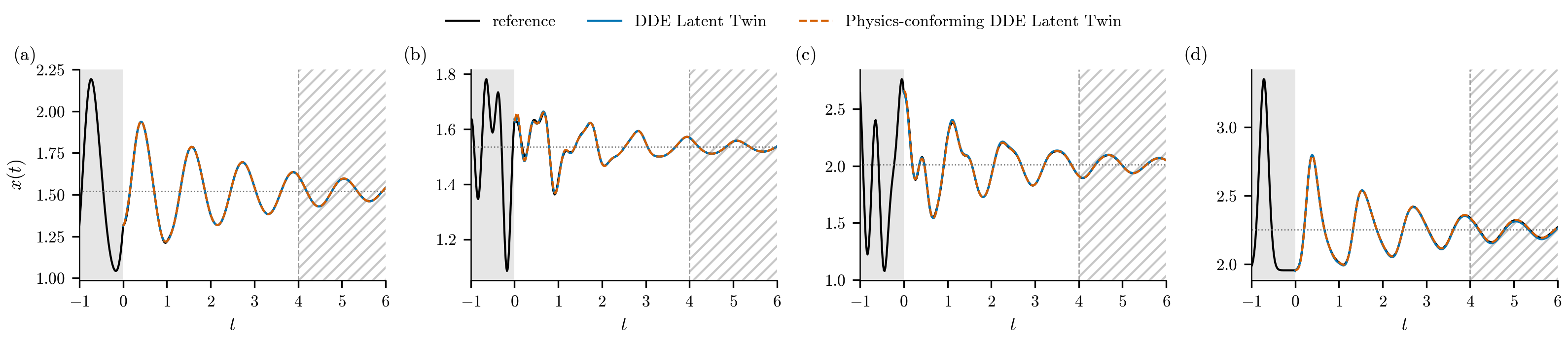}
    \caption{Reference trajectories (black) and predictions $\widehat x(t)=\Psi(t;0,\phi)(0)$ of the standard DDE Latent Twin (blue) and the Physics-conforming DDE Latent Twin (orange, dashed). (a)--(c) Test histories of ranks $16$, $32$, and $48$ of $64$, ranked by the conforming twin's time-averaged history error. (d) The Gaussian pulse $\phi_{\mathrm{ood}}$. The gray interval contains the initial history, the dotted line marks the equilibrium $C(\phi)/(1+a\tau)$, and the interval $4<t\le6$ lies beyond the times used in the training losses.} \label{fig:recycling-trajectories}
\end{figure}

\begin{figure}[tb]
    \centering
    \includegraphics[width=\linewidth]{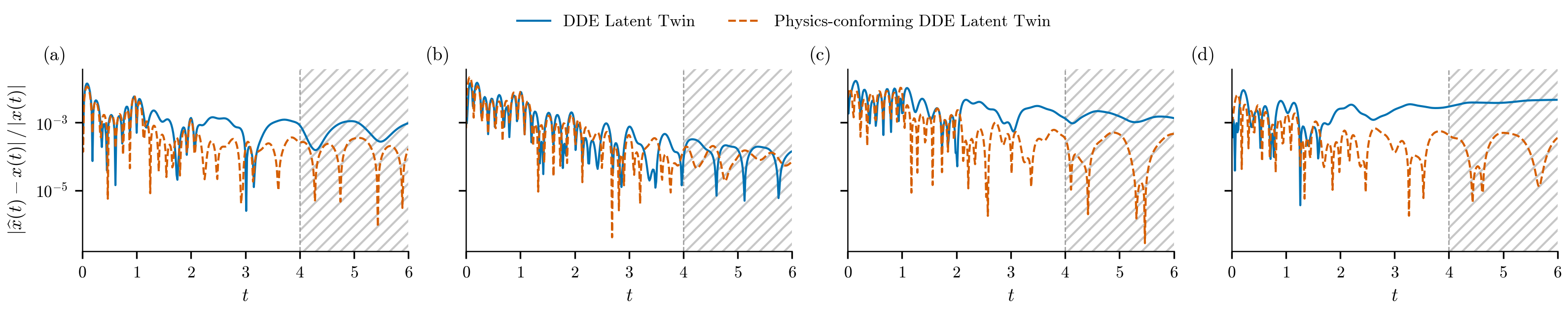}
    \caption{Relative endpoint error $|\widehat x(t)-x(t)|/|x(t)|$ for the four histories in \Cref{fig:recycling-trajectories}, in the same order. Blue and orange curves show the standard and Physics-conforming DDE Latent Twins, respectively.} \label{fig:recycling-trajectory-errors}
\end{figure}

Both Latent Twins start from the same network initialization and use the same sampled training pairs. Training uses Adam for $2000$ epochs, with $32$ batches of $128$ pairs per epoch, learning rate $3\times10^{-3}$ with cosine decay to $10^{-5}$, and gradient clipping at $10$. The primary losses are evaluated as mean-squared errors at the history nodes. Settings are selected using $64$ independent validation histories, with errors evaluated on both $[0,4]$ and $(4,6]$. Training losses use only pairs satisfying $0\le s\le t\le4$. For the Physics-conforming DDE Latent Twin, conservation against the represented source holds up to round-off, while the defect against the exact initial function is $|C(R_NP_N\phi)-C(\phi)|$. For the out-of-distribution test, we use a Gaussian pulse, whose parameters are displayed here to two decimal places,
\[
    \phi_{\mathrm{ood}}(r)
    \approx
    1.96+1.39
    \exp\!\left(-\frac{(r+0.71)^2}{2(0.10)^2}\right).
\]
The pulse is evaluated without retraining, and its conserved quantity is computed from its analytical integral. \Cref{fig:recycling-trajectories} shows predictions for three independent test histories and this pulse, with their corresponding endpoint errors in \Cref{fig:recycling-trajectory-errors}.

\subsection{Mackey--Glass} \label{app:mackey-glass}

Initial histories follow the trigonometric family of \Cref{app:recycling}, with mean level $c\sim\mathcal U(0.5,1.5)$ and amplitudes satisfying $\sum_k|A_k|\le0.6c$; approximately one quarter are constant. Training, validation, and test sets contain independent initial histories. Reference solutions use the method of steps with DOP853, relative tolerance $10^{-10}$, and absolute tolerance $10^{-12}$, restarting at multiples of $\tau$. Histories are stored at $65$ equispaced nodes. The DDE Latent Twin and DeepONet sample a prediction gap uniformly on the stored grid within $[0,4\tau]$, followed by a uniformly sampled admissible source time. Normalization statistics use only training trajectories on $[-\tau,4\tau]$. Evaluation uses the $97$ target times $t_j=j\tau/16$, $j=0,\ldots,96$, with predictions starting from $s=0$.

\begin{figure}[tb]
    \centering
    \includegraphics[width=0.95\linewidth]{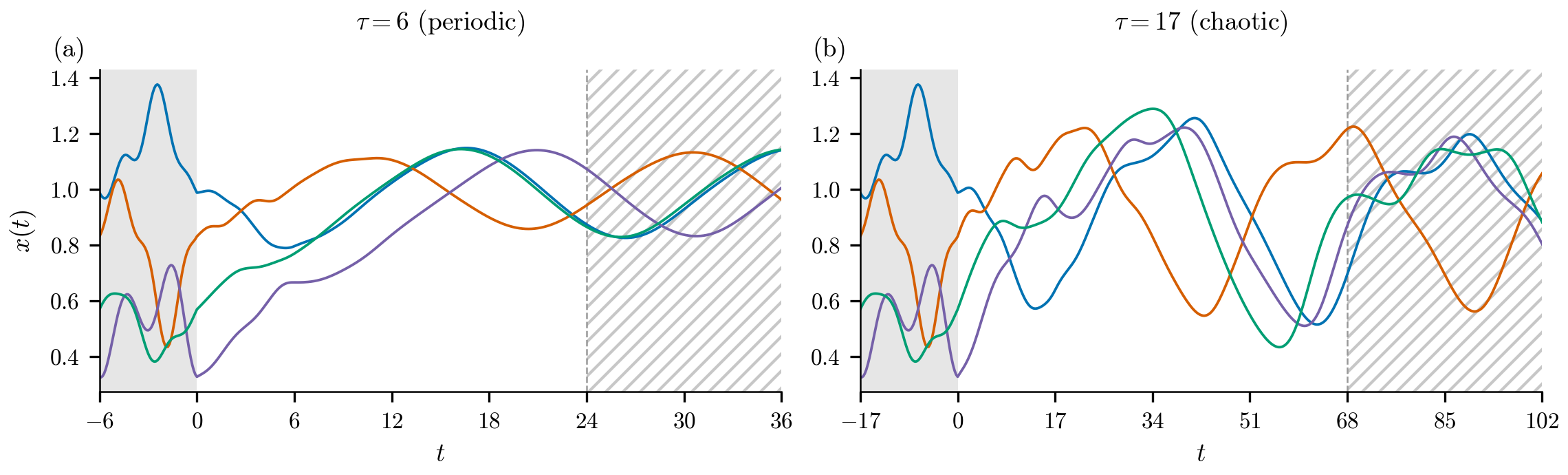}
    \caption{Four reference trajectories of the Mackey--Glass equation for $\tau=6$ (left) and $\tau=17$ (right). The gray interval contains the initial histories. The interval $4\tau<t\le6\tau$ lies beyond the times used to fit the models.} \label{fig:mg-data}
\end{figure}

The DDE Latent Twin uses $20$ clamped cubic B-spline coefficients per history, latent dimension $q=32$, and two hidden $\tanh$ layers of width $64$ in each encoder and decoder network. Its generator uses the dissipative parameterization of the standard DDE Latent Twin in \Cref{app:recycling}, with time scaled by $\tau$. Reconstruction and prediction losses have equal weights and are normalized by the training-data variance. Training uses Adam for $2000$ epochs, with $32$ batches of $128$ pairs per epoch and initial learning rate $3\times10^{-3}$. The DeepONet receives the same spline coefficients through its branch network and the coordinates $((t-s)/(4\tau),r/\tau)$ through its trunk network. Both networks return $64$ features and use $\tanh$ activations. For $\tau=6$, each has three hidden layers of width $64$; for $\tau=17$, four hidden layers of width $128$. The DeepONet minimizes prediction loss using the same pair sampling, epoch count, and batch sizes, with initial learning rates $10^{-3}$ and $3\times10^{-3}$, respectively. Both methods use cosine learning-rate decay to $10^{-5}$ and gradient clipping at $10$.

The Neural DDE approximates $f(x(t),x(t-\tau))$ using two hidden ReLU layers, with width $128$ for $\tau=6$ and $64$ for $\tau=17$. Prediction uses classical RK4 with step $\tau/64$ and interpolation of delayed values between stored nodes. Training minimizes rollout prediction error, increasing the rollout length from $16$ to $128$ steps. Adam uses $6000$ updates, batch size $64$, and initial learning rate $3\times10^{-3}$, with cosine decay to $10^{-5}$ and gradient clipping at $10$. EDMD uses normalized history values, $2048$ random Fourier features, and a constant in its dictionary. Its one-step Koopman matrix is fitted by ridge regression on consecutive training windows. The selected ridge parameters are $10^{-8}$ for $\tau=6$ and $10^{-6}$ for $\tau=17$. Fourier-feature bandwidth multipliers are $1$ and $0.5$, respectively, relative to the median distance between sampled training windows. \Cref{tab:mg-parameters} gives the model sizes. Fixed spline transformations and randomly generated Fourier-feature parameters are excluded from these counts.

\begin{table}[tb]
    \centering\small
    \caption{Trainable parameters of the neural models and fitted matrix coefficients of EDMD.} \label{tab:mg-parameters}
    \begin{tabular}{lrr}
        \toprule
        Method & $\tau=6$ & $\tau=17$\\
        \midrule
        DDE Latent Twin & $17{,}204$ & $17{,}204$\\
        DeepONet        & $26{,}497$ & $118{,}657$\\
        Neural DDE      & $17{,}025$ & $4{,}417$\\
        EDMD            & $4{,}468{,}996$ & $4{,}468{,}996$\\
        \bottomrule
    \end{tabular}
\end{table}

\begin{figure}[tb]
    \centering
    \includegraphics[width=0.95\linewidth]{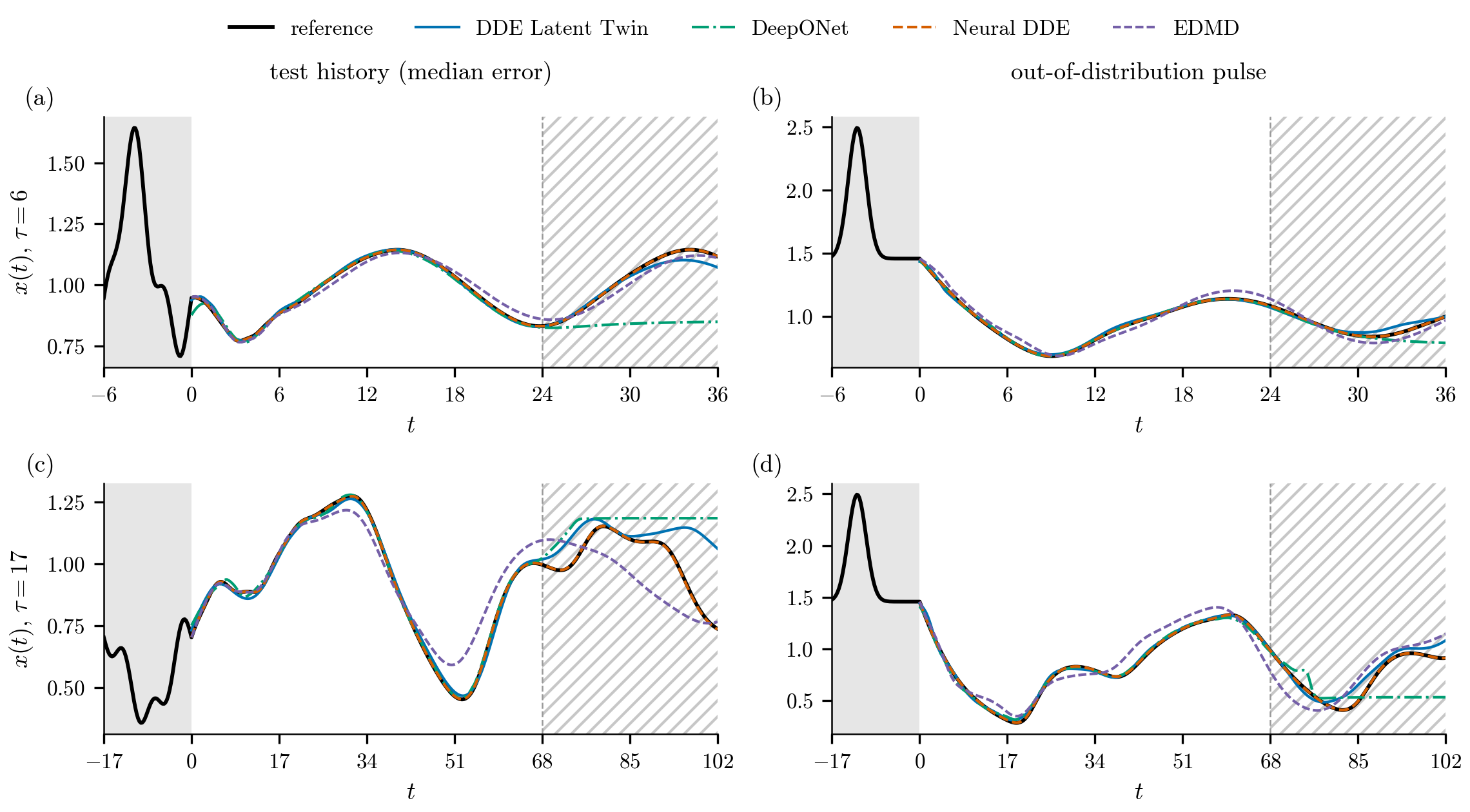}
    \caption{Reference and predicted trajectories for $\tau=6$ (top) and $\tau=17$ (bottom). Left: an unseen initial history. Right: a prescribed Gaussian pulse outside the training family. Predictions start from $s=0$. The interval $4\tau<t\le6\tau$ lies beyond the times used to fit the models.} \label{fig:mg-trajectories}
\end{figure}

Settings are selected separately for each method and delay using validation errors within and beyond $4\tau$. Model selection therefore uses validation trajectories through $6\tau$, while model fitting remains restricted to training data through $4\tau$. Additional tests use eight initial histories from each of four families: Gaussian pulses, nonperiodic ramps, higher-frequency histories with modes $4$--$6$, and histories with mean levels in $[1.8,2.5]$. The pulse shown in \Cref{fig:mg-trajectories} is fixed independently of model selection.

Timings use double precision on one CPU thread of an Apple M1 with $16$\,GB memory. For one new initial history, each method returns all $97$ target histories. We report the smallest of three median timings over $16$ initial histories, after three warm-up calls. Precomputed-query timings exclude the one-time calculation of latent matrix exponentials, DeepONet trunk values, and EDMD readout operators; recomputed-query timings include these calculations. Batched timings return predictions for all $64$ test histories together and report the cost per initial history. Neural DDE and reference-solver timings include integration to the final target time. The reference solver is implemented in NumPy/SciPy, whereas the neural models use PyTorch. Data generation and training costs are excluded.

\subsection{Machining chatter}
\label{app:chatter}

\begin{figure}[tb]
    \centering
    \includegraphics[width=0.9\linewidth]{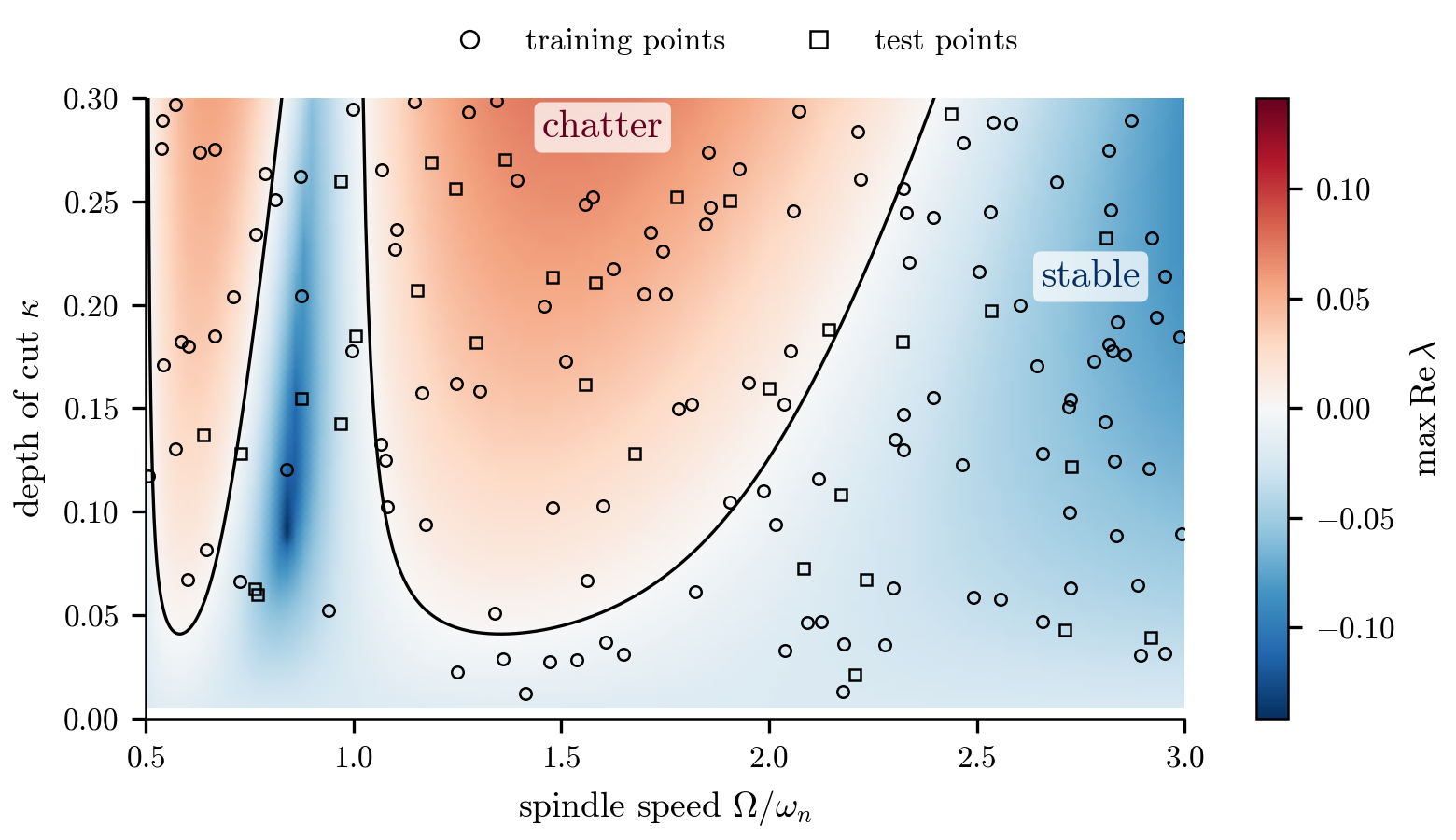}
    \caption{Reference stability chart of the turning model. Color indicates the largest real part of the characteristic roots: red denotes growing vibrations and blue denotes decay. Black curves mark the stability boundaries. Circles and squares show the $128$ training and $32$ test operating points, respectively, each with four initial histories.} \label{fig:chatter-stability}
\end{figure}

Operating points are sampled independently with $\Omega/\omega_n\in[0.5,3]$ and $\kappa\in[0.01,0.3]$. At each point, four initial displacement histories are formed from three sinusoidal components with frequencies in $[0.3,2]$, Gaussian amplitudes, and uniform phases. Velocity histories are their derivatives. Reference trajectories use the method of steps with DOP853, relative tolerance $10^{-10}$, and absolute tolerance $10^{-12}$. Each displacement--velocity history contains $65$ nodes per component on the normalized interval $r/\tau\in[-1,0]$. Training pairs satisfy $0\le s\le t\le60$. Their gaps are sampled uniformly on the stored grid with spacing $0.5$, followed by uniformly sampled admissible source times. History errors include both components, using trapezoidal quadrature as in \Cref{eq:history-error}. The sampled operating points are shown in \Cref{fig:chatter-stability}.

Reference stability is determined by the rightmost roots of
\[
    \lambda^2+2\zeta\lambda+1 +\kappa(1-\mathrm e^{-\lambda\tau})=0.
\]
We approximate these roots by Chebyshev collocation of the history generator, comparing orders $48$ and $64$, and check the boundary against the analytical expressions in \cite[Eqs.~(36), (38)]{insperger2007state}. The classification grid contains $126$ spindle speeds in $[0.5,3]$ and $76$ depths of cut in $[0.005,0.3]$. Classification errors compare the signs of the reference and predicted growth rates on this grid. Reference stability labels and fine-grid classification errors are excluded from training and model selection.

The DDE Latent Twin uses linear encoder and decoder maps and the parameter-dependent evolution
\[
    m_{s\to t}(z;\tau,\kappa) =\mathrm e^{(t-s)A(\tau,\kappa)}z, \qquad A(\tau,\kappa)=A_0+\tau^{-1}A_1+\kappa A_2.
\]
The factor $\tau^{-1}$ accounts for the rescaling of the history interval, while $\kappa$ enters the delayed feedback linearly. The encoder, decoder, and three generator matrices are learned jointly. For $q=24$, encoder and decoder initialization uses the leading singular vectors of normalized training history snapshots; the generator matrices start from small random entries. In the current implementation, these initialization snapshots extend through $t=90$, while loss minimization uses only pairs through $t=60$. Training minimizes relative prediction loss plus $0.1$ times relative reconstruction loss. Adam uses $40000$ updates, batch size $256$, and initial learning rate $3\times10^{-3}$, with cosine decay to $3\times10^{-5}$ and gradient clipping at $10$.

\begin{figure}[tb]
    \centering
    \includegraphics[width=0.95\linewidth]{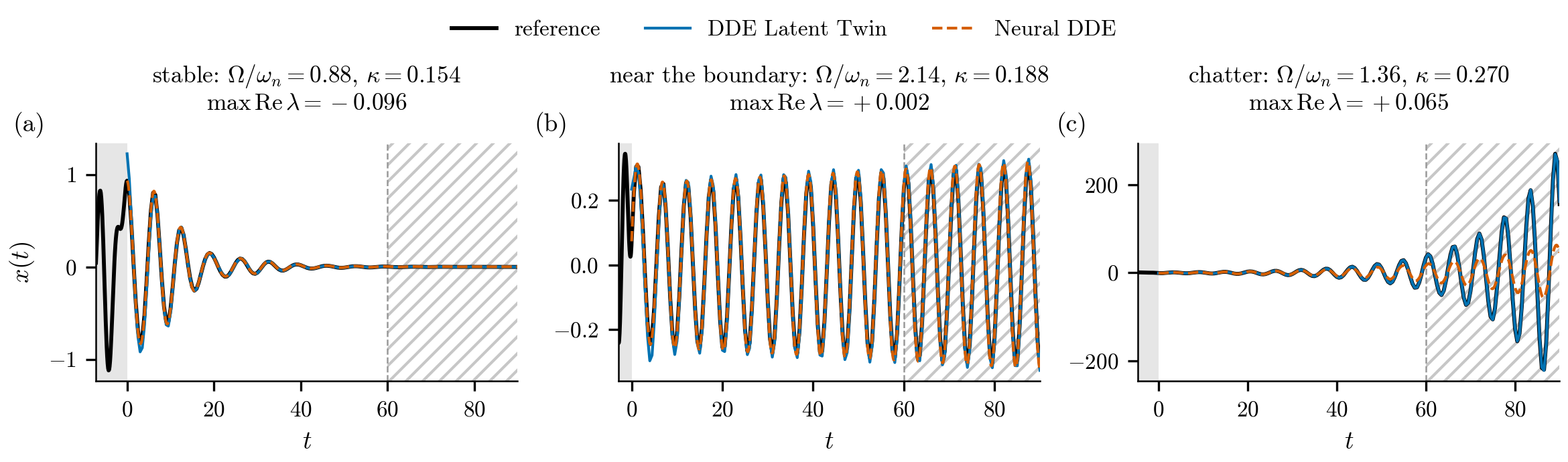}
    \caption{Reference and predicted vibrations at stable, near-boundary, and unstable test operating points. Predictions start from $s=0$. The gray interval contains the initial history. The interval $60<t\le90$ lies beyond the times used in the training losses.} \label{fig:chatter-trajectories}
\end{figure}

The Neural DDE receives the present and delayed displacement and velocity together with $\kappa$. Its vector field uses two hidden SiLU layers of width $64$ and is integrated by RK4 with step $\tau/64$. Training uses amplitude-normalized source histories and rollouts increasing from $16$ to $256$ steps. Adam uses $12000$ updates, batch size $64$, and initial learning rate $3\times10^{-3}$, with the same decay and clipping conventions. Stability is estimated from the vector-field Jacobians at the origin, followed by characteristic-root collocation. The DDE Latent Twin has $7968$ trainable parameters, compared with $4674$ for the Neural DDE. Settings are selected using trajectory errors at validation operating points, including times beyond $60$. The additional $q=12$ DDE Latent Twin has $3552$ trainable parameters and is initialized from Legendre--tau. It uses $40000$ updates, unit reconstruction weight, and initial learning rate $3\times10^{-4}$; the remaining training settings are unchanged. Representative vibration predictions are shown in \Cref{fig:chatter-trajectories}.

\subsection{Spatial delayed recycling} \label{app:recycling2d}

The spatial discretization uses a cell-centered $128\times128$ grid and the five-point Neumann Laplacian. Its cosine eigenvectors separate the semi-discrete system into scalar DDEs,
\[
    c_k'(t)=-(D\mu_k+a)c_k(t)+a\,c_k(t-\tau).
\]
Here $k=(k_1,k_2)$ indexes the spatial cosine mode $\cos(\pi k_1x_1)\cos(\pi k_2x_2)$, $c_k(t)$ is its coefficient, and $-\mu_k$ is the corresponding eigenvalue of the discrete Laplacian. Reference solutions retain the cosine modes $0\le k_1,k_2<32$ and use the method of steps with DOP853, relative tolerance $10^{-10}$, and absolute tolerance $10^{-12}$. The modal solutions are checked against direct integration of the full grid system.

Initial histories consist of moving Gaussian deposits on a uniform background,
\[
    \phi(x,r) =c+\sum_{j=1}^{J}H_j \exp\!\left( -\frac{|x-x_j-v_jr|^2}{2w_j^2} \right), \qquad r\in[-\tau,0].
\]
The number of deposits $J$ is sampled uniformly from $\{2,3,4\}$, with independent background levels $c\sim\mathcal U(1,2)$, heights $H_j\sim\mathcal U(1,2)$, widths $w_j\sim\mathcal U(0.04,0.08)$, and positions $x_j$ uniform on $[0.15,0.85]^2$. Each velocity component is Gaussian with mean zero and standard deviation $0.3/\tau$. The Gaussian profiles are expanded in the cosine basis using midpoint quadrature with $512$ points per spatial direction. Reference values of $C(U_0)$ are computed from the spatial mean using $64$-point Gauss--Legendre quadrature over the history interval.

The spatial basis is constructed by an SVD of the training snapshot matrix expressed in orthonormal cosine coordinates. The constant spatial coefficient is retained separately, and the leading $127$ right singular vectors of the nonconstant coefficients provide the remaining spatial modes. The SVD uses up to $40{,}000$ sampled training snapshots on $[-\tau,4]$. Each retained spatial coordinate is sampled at $65$ history nodes and represented by a least-squares fit using $20$ clamped cubic B-splines. The encoder and decoder have no hidden layers and map between the resulting $2{,}560$ coefficients and $q=512$ latent coordinates. Each DDE Latent Twin contains $3{,}148{,}800$ trainable parameters, including the generator parameterization; the spatial and spline bases are fixed. The Physics-conforming construction follows \Cref{app:recycling}. Encoder shifts match the latent conserved quantity to that of the represented source, the projected generator preserves the latent mean, and the decoder correction changes only the constant spatial mode. These modifications preserve $C(R_NP_NU_s)$ independently of the network weights.

Training uses equally weighted reconstruction and prediction losses, evaluated as mean-squared errors at the history nodes in the retained spatial coordinates and normalized by the training-data variance. Orthogonality separates full-field squared error into retained-coordinate error and a fixed spatial truncation term. Normalization statistics use only the spline coefficients of the initial training histories. Each batch uses one gap $t-s$, sampled uniformly from the stored grid with spacing $1/64$. Trajectories and admissible source times are sampled independently, subject to $0\le s\le t\le4$. Sharing the gap requires only one matrix exponential per batch. Both constructions use the same initialization and sampled pairs. Adam is run for $1000$ epochs, with $32$ batches of $128$ pairs per epoch, learning rate $3\times10^{-3}$ with cosine decay to $10^{-5}$, and gradient clipping at $10$.

We tested $64$, $128$, and $256$ spatial modes, each with latent dimension $q=256$ or $q=512$, using one training seed. Validation errors over $[0,6]$ were used to select $128$ spatial modes and $q=512$. The selected setting was then trained with three seeds. Spatial basis construction and network training use only data through $t=4$.

Prediction errors compare reconstructed histories with the full reference histories, including discarded spatial components. History errors are evaluated at $t_j=j/16$, $j=0,\ldots,96$, using the spatial grid inner product and trapezoidal quadrature over the history interval. The conserved quantity is evaluated from the spatial mean using exact spline integrals. We distinguish preservation of $C(R_NP_NU_0)$ from agreement with the reference value $C(U_0)$; their difference is the source representation error. Additional tests use eight smooth random initial histories with cosine modes $0\le k_1,k_2<12$, Gaussian amplitudes decreasing as $(1+k_1^2+k_2^2)^{-3/2}$, and three temporal Fourier components. Their background levels are uniform on $[1,2]$, and both the spatial fluctuations and spatial mean vary over the history interval. For these histories, the mean errors on $[0,4]$ are $8.5\%$ for the standard DDE Latent Twin and $7.9\%$ for the Physics-conforming DDE Latent Twin; on $4<t\le6$, they are $3.3\%$ and $3.2\%$, respectively. Conservation of the represented source remains satisfied to round-off, while the maximum relative source representation error is $4.0\times10^{-6}$.

\begin{figure}[tb]
    \centering
    \includegraphics[width=0.95\linewidth]{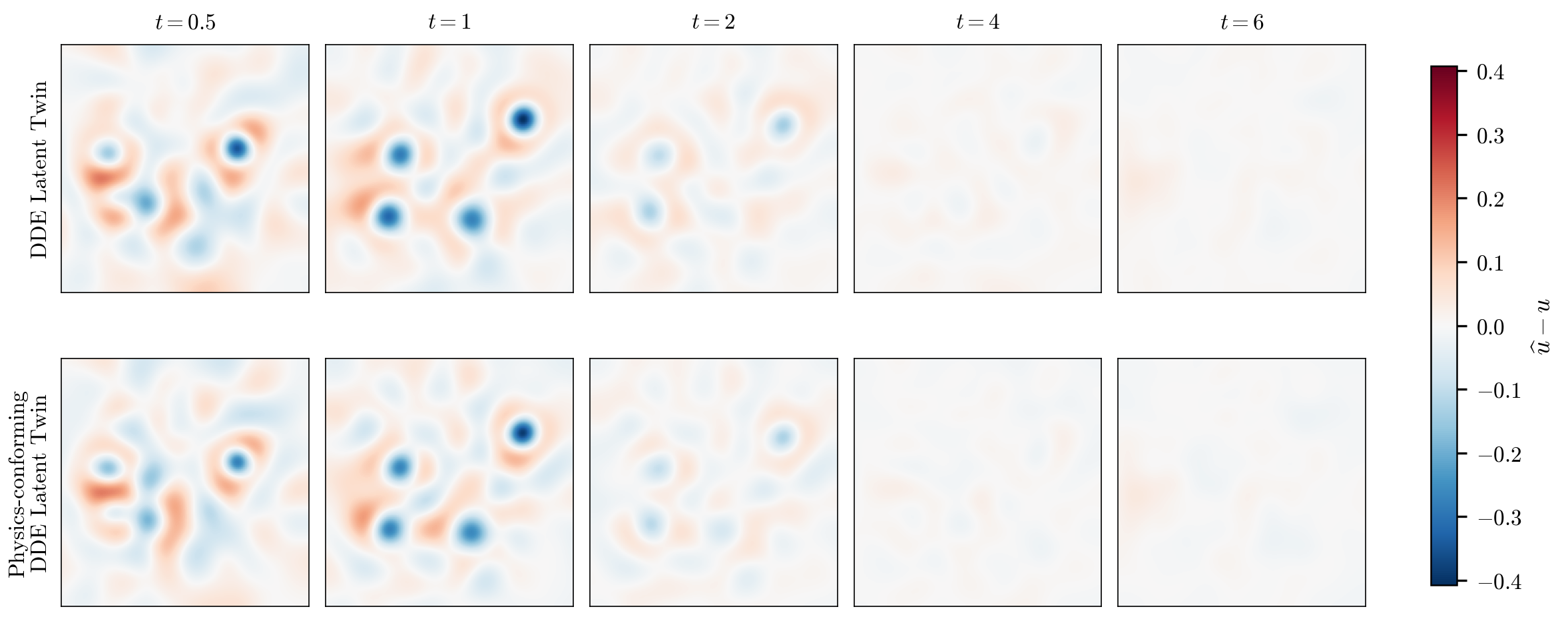}
    \caption{Pointwise field errors for the test history shown in \Cref{fig:recycling2d-predictions}. Rows correspond to the standard and Physics-conforming DDE Latent Twins; columns correspond to $t=0.5,1,2,4,$ and outside the training interval $t = 6$. Predictions start from $s=0$.} \label{fig:recycling2d-field-errors}
\end{figure}

\subsection{Delayed wave equation} \label{app:wave2d}

For sufficiently regular solutions of \Cref{eq:wave2d}, differentiation of \Cref{eq:wave-energy}, integration by parts, and Young's inequality give
\[
    \frac{\mathrm d}{\mathrm dt}E(U_t) \le -\left(\mu_1-\frac{|\mu_2|+\xi}{2}\right) \|u_t(\cdot,t)\|_{L^2(\Omega)}^2 -\frac{\xi-|\mu_2|}{2} \|u_t(\cdot,t-\tau)\|_{L^2(\Omega)}^2.
\]
Thus, $E$ is nonincreasing when $|\mu_2|\le\xi\le2\mu_1-|\mu_2|$, including $\mu_2=0.3$ and $\xi=0.5$. For $\mu_2=\xi=0.8$, the same calculation gives $\frac{\mathrm d}{\mathrm dt}E(U_t)\le2\omega E(U_t)$ with $\omega=\mu_2-\mu_1=0.3$. The resulting exponential bound limits energy growth but does not prescribe its actual rate.

The spatial discretization uses the five-point Dirichlet Laplacian on $128\times128$ interior grid points. Initial histories contain $36$ sine modes with indices $1\le k_1,k_2\le6$. These modes evolve independently, allowing reference solutions to be computed mode by mode using the method of steps with DOP853, relative tolerance $10^{-10}$, and absolute tolerance $10^{-12}$. Growing modes are identified from the characteristic roots using Chebyshev collocation and Newton refinement. Random initial histories combine oscillations at the undamped modal frequencies with two temporal Fourier components having independent Gaussian amplitudes and uniform phases. Spatial amplitudes decrease as $(k_1^2+k_2^2)^{-1}$, and each history is rescaled to unit coefficient size. A smooth correction enforces compatibility with the equation at $t=0$ while preserving the initial displacement and velocity.

Each modal history is sampled at $65$ equispaced nodes and fitted by $20$ clamped cubic B-splines, giving $720$ coefficients per history. The numerical energy $E_N$ uses analytical spline derivatives and four-point Gauss--Legendre quadrature on each knot interval. For the Physics-conforming DDE Latent Twin, the coefficients are transformed so that their squared Euclidean norm equals this energy. The encoder then projects orthogonally onto a learned subspace of dimension $q=256$, and the decoder embeds the latent state into the same subspace and reverses the transformation. Consequently,
\[
    \|e(P_NU_s)\|_2^2\le E_N(R_NP_NU_s), \qquad E_N(R_Nd(z))=\|z\|_2^2.
\]
Encoding therefore cannot increase energy, and decoding identifies latent energy with reconstructed energy. The generator is parameterized as
\[
    A=\omega I+W-W^\top-LL^\top,
\]
with $\omega=0$ in the stable regime and $\omega=0.3$ in the unstable regime. Since $A+A^\top\preceq2\omega I$, the latent evolution satisfies $\|\mathrm e^{(t-s)A}z\|_2^2 \le\mathrm e^{2\omega(t-s)}\|z\|_2^2$. Together with the encoder and decoder properties, this establishes \Cref{eq:wave-discrete-bound}. For $\omega=0$, reconstructed energy is also nonincreasing with target time.

The standard DDE Latent Twin uses independent affine encoder and decoder maps on normalized spline coefficients. In the stable regime, it uses the same dissipative generator parameterization with $\omega=0$; in the unstable regime, all entries of $A$ are learned freely. Both constructions minimize equally weighted reconstruction and prediction losses, evaluated as mean-squared displacement errors at the modal history nodes and divided by the same training-data scale. Training uses Adam for $1000$ epochs, with $32$ batches of $128$ pairs per epoch, initial learning rate $3\times10^{-3}$, cosine decay to $10^{-5}$, and gradient clipping at $10$. Source and target times lie on the stored grid with spacing $1/64$. Each batch shares one uniformly sampled gap in $[0,4]$; trajectories and admissible source times are sampled independently for its individual pairs.

\begin{figure}[tb]
    \centering
    \includegraphics[width=0.9\linewidth]{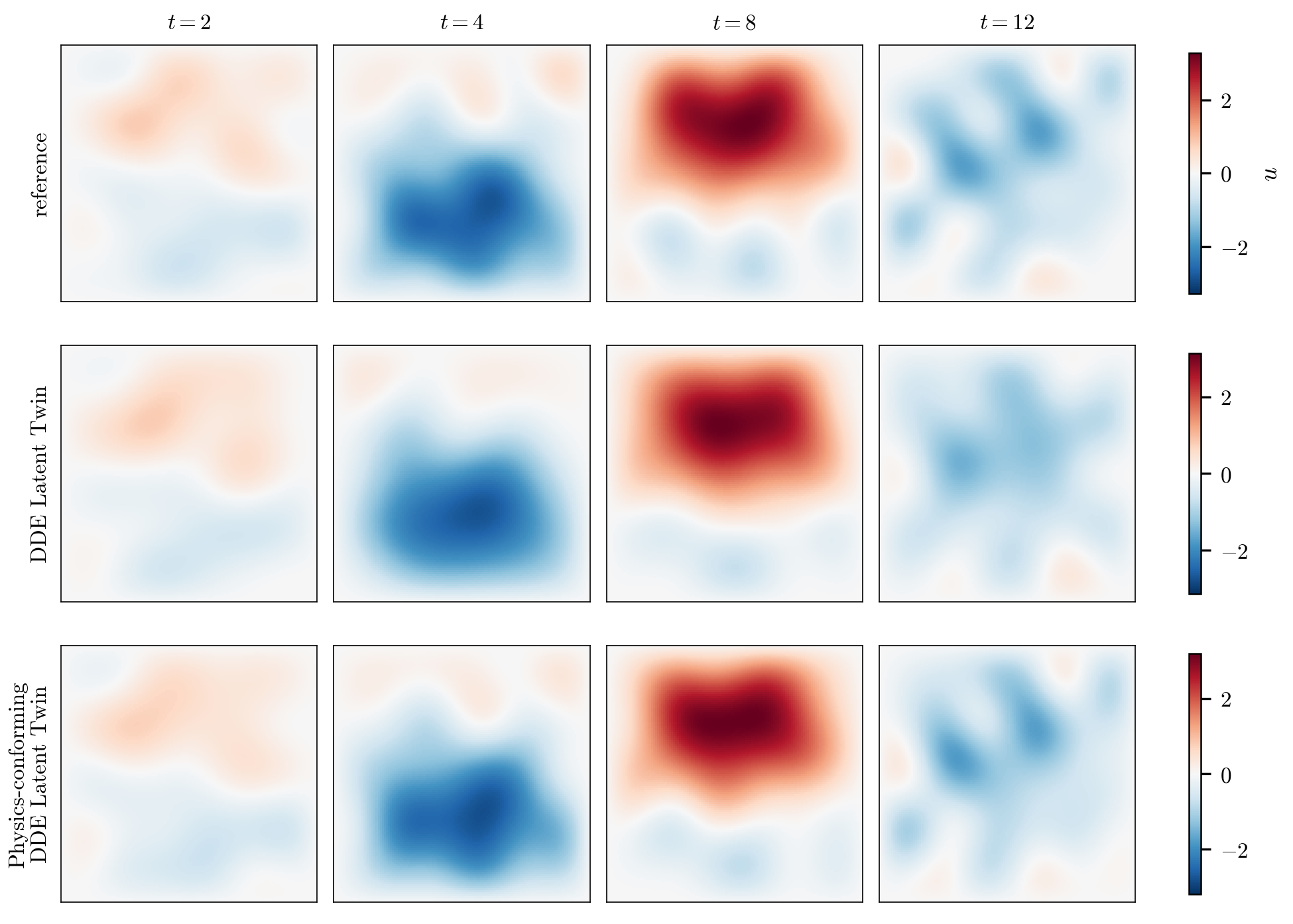}
    \caption{Reference and predicted displacement fields in the unstable regime $\mu_2=0.8$. Rows show the reference solution, standard DDE Latent Twin, and Physics-conforming DDE Latent Twin; columns correspond to $t=2,4,8,$ and outside the training interval $t = 12$. Predictions start from an independent initial history at $s=0$. Each row uses its own symmetric color scale.} \label{fig:wave-predictions}
\end{figure}

History errors use the spatial grid inner product and trapezoidal quadrature over $[-\tau,0]$, as in \Cref{eq:history-error}. Evaluation times are spaced by $1/16$. Energy curves average the per-history ratios to the represented source energy. Reference energies use the same spline representation, so the comparison evaluates the same numerical energy throughout. The guarantees concern $E_N$ of the reconstructed histories; agreement with the continuous energy and history prediction accuracy remain separate assessments. Representative displacement fields are shown in \Cref{fig:wave-predictions}.

\end{document}